\documentclass[11pt,letterpaper]{article}
\usepackage{arxiv/uwreport}
\colorlet{ReportAffiliation1}{UWReportPurple}
\definecolor{ReportAffiliation2}{HTML}{CC0000}
\definecolor{ReportAffiliation3}{HTML}{990000}
\definecolor{ReportAffiliation4}{HTML}{5A59FF}
\definecolor{ReportAffiliation5}{HTML}{F0529C}
\definecolor{ReportAffiliation6}{HTML}{4B9CD3}
\makeatletter
\newcommand{\reportaffiliationmarks}[1]{%
  \begingroup\def\reportseparator{}%
  \@for\reportid:=#1\do{%
    \reportseparator\textcolor{ReportAffiliation\reportid}{\reportid}%
    \def\reportseparator{,}}%
  \endgroup}
\makeatother
\newcommand{\reportauthor}[2]{\mbox{#1\textsuperscript{\reportaffiliationmarks{#2}}}}
\newcommand{\reportcoreauthor}[2]{\mbox{#1\textsuperscript{\reportaffiliationmarks{#2},\textcolor{UWReportPurple}{\ensuremath{\dagger}}}}}
\newcommand{\reportaffiliation}[2]{\mbox{\textcolor{ReportAffiliation#1}{\textsuperscript{#1}\,#2}}}
\newcommand{\reportaffiliationdetail}[3]{\reportaffiliation{#1}{#2}: #3}
\newcommand{\reportauthors}{%
\reportcoreauthor{Zixian Ma}{1},
\reportcoreauthor{Piotr Teterwak}{2},
\reportcoreauthor{David An}{1},
\reportcoreauthor{Jiayuan Yan}{1},
\reportcoreauthor{Qijia He}{1},
\reportcoreauthor{Xunmei Liu}{1},\\
\reportauthor{Arijit Ray}{2},
\reportauthor{Shaoxuan Li}{1},
\reportauthor{Linxin Song}{3},
\reportauthor{Bryan A. Plummer}{2},
\reportauthor{Kate Saenko}{2},
\reportauthor{Zihan Wang}{4},
\reportauthor{Zhongzheng Ren}{5,6},
\reportauthor{Ranjay Krishna}{1}}
\newcommand{\reportaffiliations}{%
\reportaffiliation{1}{UW}\quad
\reportaffiliation{2}{BU}\quad
\reportaffiliation{3}{USC}\quad
\reportaffiliation{4}{2077AI}\quad
\reportaffiliation{5}{Ai2}\quad
\reportaffiliation{6}{UNC}}
\newcommand{\reportaffiliationdetails}{%
\textcolor{UWReportPurple}{\ensuremath{\dagger}} Core contributors.\par
\reportaffiliationdetail{1}{UW}{University of Washington};
\reportaffiliationdetail{2}{BU}{Boston University};
\reportaffiliationdetail{3}{USC}{University of Southern California};\\
\reportaffiliation{4}{2077AI};
\reportaffiliationdetail{5}{Ai2}{Allen Institute for AI};
\reportaffiliationdetail{6}{UNC}{University of North Carolina at Chapel Hill}.}
\makeatletter
\newcommand{\reportaffiliationfootnote}{%
\begingroup
\renewcommand{\thefootnote}{}%
\def\@makefntext##1{\noindent##1}%
\footnotetext[0]{\fontsize{8.5}{10}\selectfont\color{UWReportGray}\raggedright\reportaffiliationdetails}%
\endgroup}
\makeatother

\newcommand{\lookaheadevidence}{%
\begin{figure}[!htb]\centering
\begin{minipage}[t]{.48\linewidth}\vspace{0pt}\centering
\includegraphics[width=\linewidth]{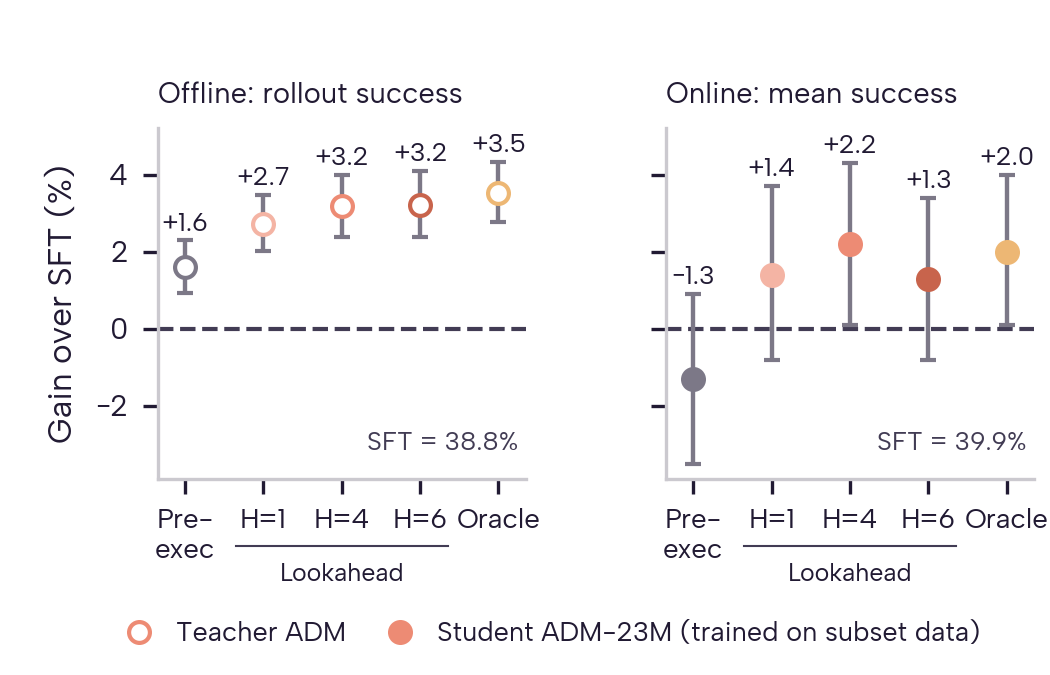}
\captionsetup{type=figure,font=footnotesize}\caption{\textbf{Lookahead improves teacher and student decisions.} ADM-23M trains on 1.4k subset states. Panels report held-out rollout gains (left) and three-benchmark student gains (right).}\label{fig:evidence-gains}
\end{minipage}\hfill
\begin{minipage}[t]{.50\linewidth}\vspace{0pt}\centering
\includegraphics[width=\linewidth]{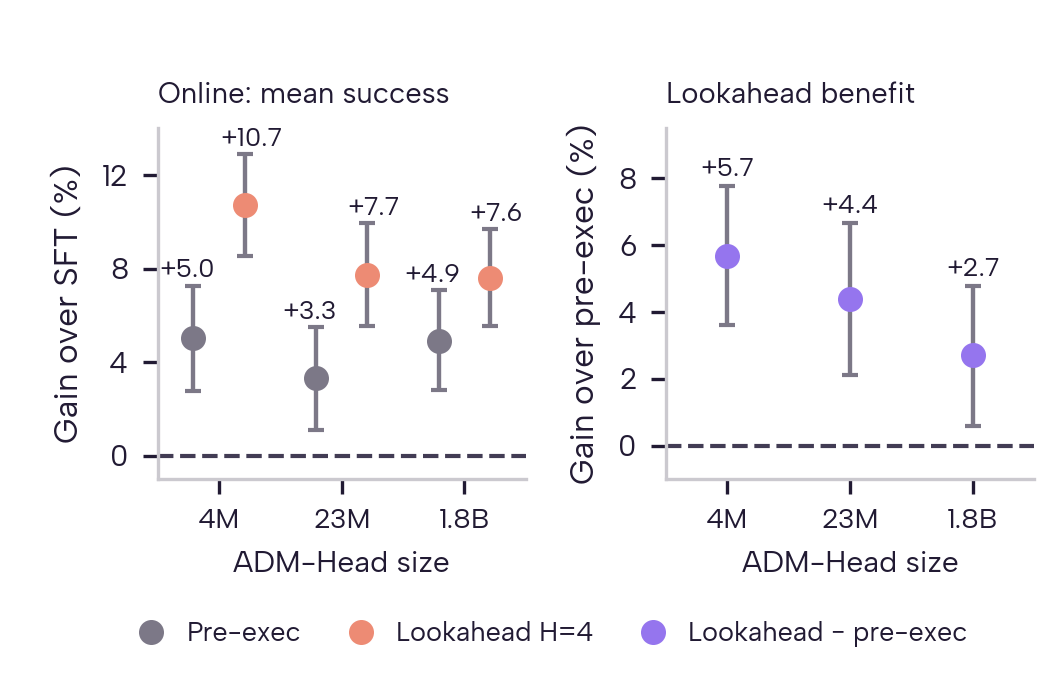}
\captionsetup{type=figure,font=footnotesize}\caption{\textbf{A 4M head is competitive with larger heads.} Lookahead helps all tested sizes, and the 4M head achieves the highest success (three runs). Panels show gains over SFT-4B (left) and paired gains over pre-execution supervision (right).}\label{fig:head-size-ablation}
\end{minipage}
\end{figure}}

\newcommand{\efficiencyevidence}{%
\begin{figure}[t]\centering
\begin{minipage}[t]{\linewidth}\vspace{0pt}\centering
\includegraphics[width=\linewidth]{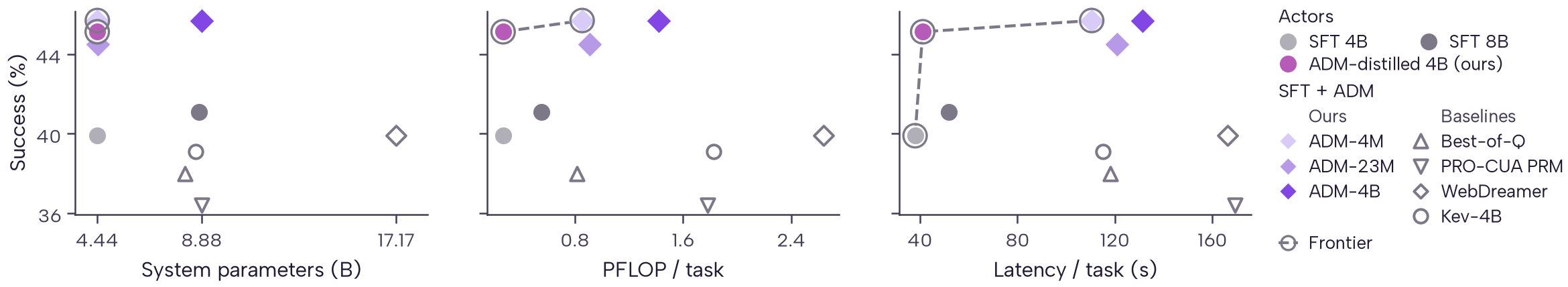}
\captionsetup{type=figure,font=footnotesize}\caption{\textbf{System inference efficiency.} ADM-4M matches ADM-4B's 45.7\% success with about 40\% fewer inference FLOPs. Panels compare total actor and ADM parameters, PFLOPs per task, and model time; rings mark Pareto frontiers.}\label{fig:performance-cost}
\end{minipage}
\end{figure}}
\newcommand{\transferevidence}{%
\begin{figure}[!t]\centering
\begin{minipage}[t]{\linewidth}\vspace{0pt}\centering
\includegraphics[width=\linewidth]{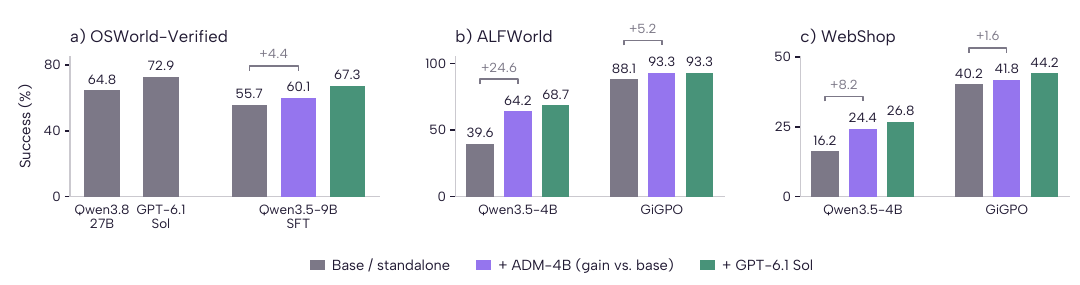}
\captionsetup{type=figure,font=footnotesize}\caption{\textbf{Generalization across environments.} ADM-4B improves success across desktop, household, and shopping tasks with multiple actors. Brackets show absolute success gains over the corresponding actor; green bars use GPT-6.1 Sol for action decisions.}\label{fig:beyond-web}
\end{minipage}
\end{figure}}
\newsavebox{\offlineimprovementbox}

\newcommand{\onlineimprovementevidence}{%
\begin{figure}[!htb]\centering
\begin{minipage}[t]{\linewidth}\vspace{0pt}\centering
\includegraphics[width=\linewidth]{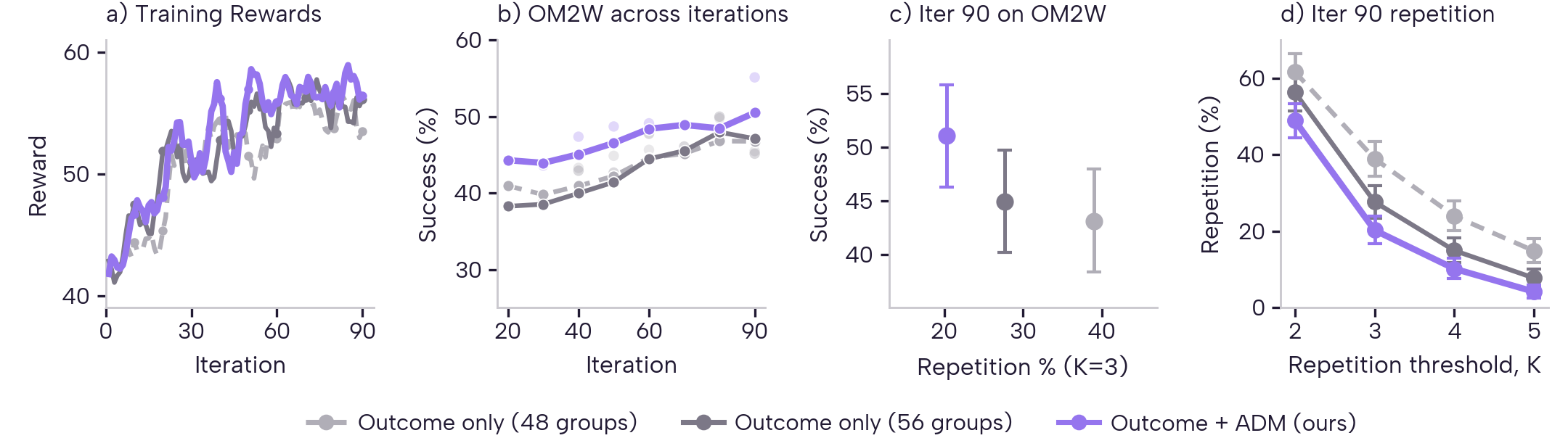}
\captionsetup{type=figure,font=footnotesize}\caption{\textbf{RL success and repetition.} ADM-guided RL improves success and reduces repeated actions; panels (a,b) show training curves and (c,d) show iteration-90 outcomes, with vertical bars denoting 95\% task-bootstrap CIs. Success follows OpenWebRL\textquotesingle{}s evaluation protocol~\cite{yang2026openwebrl}, excluding aborted tasks and using GPT-4.1 as judge~\cite{openai2025gpt41}.}\label{fig:rl-curves}
\end{minipage}
\end{figure}}
\newcommand{\rlablationevidence}{%
\begin{figure}[!htb]\centering
\begin{minipage}{\linewidth}\centering
\includegraphics[width=\linewidth]{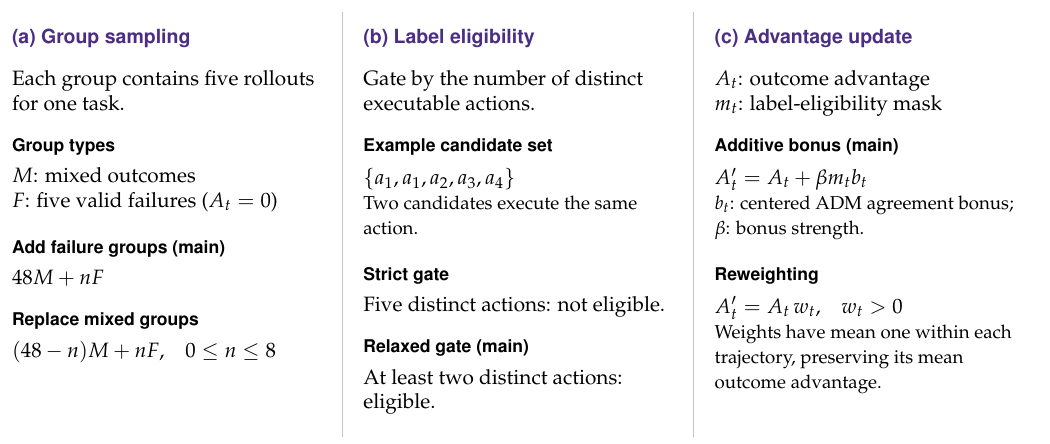}
\captionsetup{type=figure,font=footnotesize}\caption{\textbf{RL ablation setups.} Tables~\ref{tab:rl-ablations} and~\ref{tab:rl-difficulty} vary group sampling, label eligibility, and advantage updates. Each group contains five rollouts; gates require five or at least two distinct actions, and credit uses an additive bonus or positive, mean-preserving weights.}\label{fig:rl-ablation-setups}\end{minipage}
\end{figure}}

\newcommand{\earlylookaheadexamples}{%
\begin{figure}[!htb]\centering
\includegraphics[width=\linewidth]{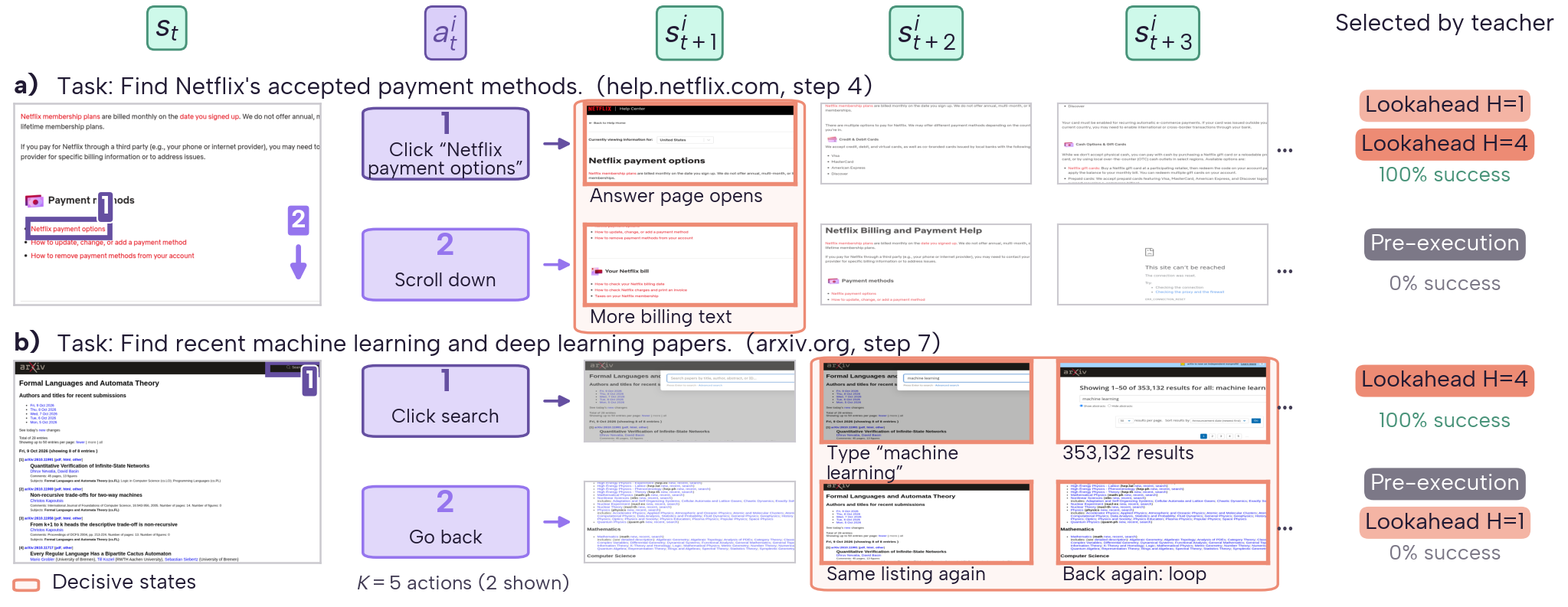}
\captionsetup{font=footnotesize}
\caption{\textbf{Lookahead examples.} Selected states show how lookahead corrects pre-execution errors. The $H=4$ teacher succeeds on Netflix Help and arXiv; $H=1$ succeeds only on Netflix Help.}\label{fig:lookahead-examples}
\end{figure}}

\newcommand{\earlyrolloutsupervision}{%
\begin{figure}[!htb]\centering
\includegraphics[width=\linewidth]{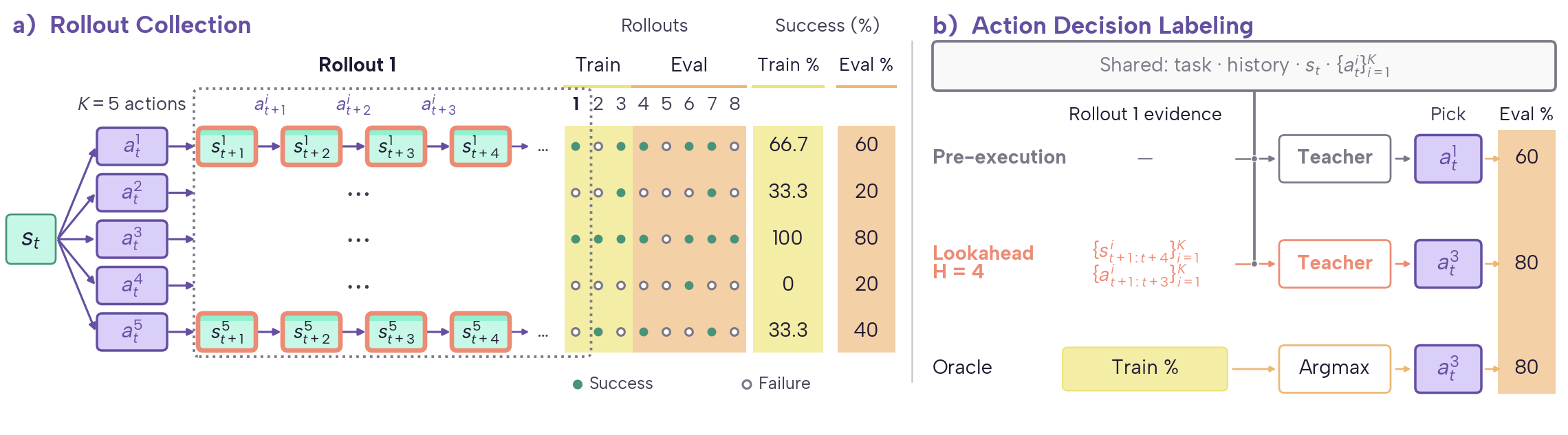}
\caption{\textbf{Rollout supervision.} We split each candidate's rollouts into disjoint sets for supervision and evaluation. Rollouts 1--3 estimate each candidate's value $\hat Q(s,a)$, which provides the training signal and defines the oracle's choice, $\arg\max_a \hat Q(s,a)$. Rollouts 4--8 are held out to evaluate the candidates.}\label{fig:offline-evaluation}
\end{figure}}

\newcommand{\earlyapiscale}{%
\begin{figure}[!htb]\centering
\includegraphics[width=\linewidth]{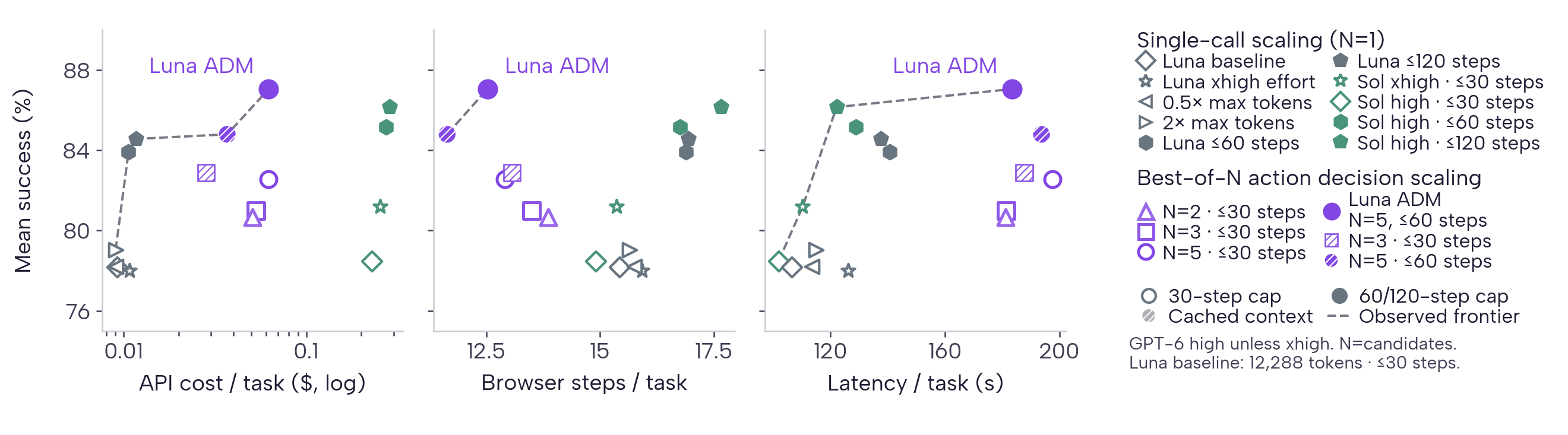}
\caption{\textbf{API test-time scaling.} API action decision scaling extends the Pareto frontier. Luna ADM uses GPT-6 Luna to select among $N$ candidate actions; purple denotes best-of-$N$ scaling, while gray and green denote single-call scaling.}\label{fig:api-cost}
\end{figure}}

\begin{document}
\reporttitle
\reportaffiliationfootnote
\begin{abstract}
Choosing a plausible action does not guarantee progress toward a computer-use task. We introduce Action Decision Models (ADMs), which learn action preferences reusable for both test-time scaling and actor improvement. A teacher uses privileged lookahead to compare short continuations of competing actions; a student learns these preferences from the current observation and interaction history alone. Across three web benchmarks, ADM-based test-time scaling improves mean task success by over 5\% with local browsers and 7.2\% under stealth browsers, including about 10\% on WebVoyager. Qwen3.5-9B SFT with ADM reaches 60.1\% success on OSWorld-Verified. A compact 4M-parameter head matches the 4B decoder's web success with about 40\% fewer system FLOPs. Reusing the preferences for actor learning improves success by 5.7\% through offline preference training and by up to 8\% over outcome-only baselines in online RL on Online-Mind2Web.
\par\vspace{10pt}\noindent{
\begin{tabular}{@{}c@{\hspace{5pt}}l@{}}
\raisebox{-.2em}{\includegraphics[height=10pt]{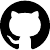}} & \href{https://github.com/RAIVNLab/action-decision-models}{\textcolor{UWReportArtifactPurple}{\nolinkurl{https://github.com/RAIVNLab/action-decision-models}}}\\[2pt]
\raisebox{-.2em}{\includegraphics[height=11pt]{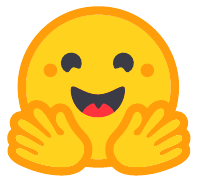}} & \href{https://huggingface.co/collections/zixianma/action-decision-models}{\textcolor{UWReportArtifactPurple}{\nolinkurl{https://huggingface.co/collections/zixianma/action-decision-models}}}\\[2pt]
\raisebox{-.2em}{\includegraphics[height=11pt]{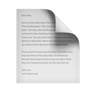}} & \href{https://raivnlab.github.io/action-decision-models}{\textcolor{UWReportArtifactPurple}{\nolinkurl{https://raivnlab.github.io/action-decision-models}}}
\end{tabular}}
\end{abstract}

\begin{figure}[!htbp]\centering
\includegraphics[width=\linewidth,trim=6.5bp 7.35bp 9.25bp 7.5bp,clip]{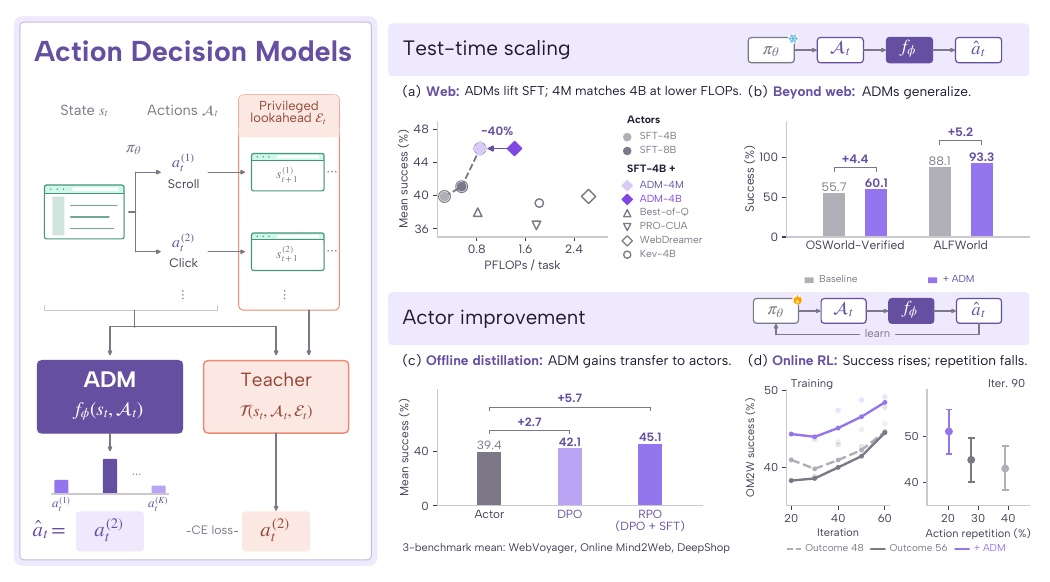}
\caption{\textbf{Action Decision Models and their applications.} Privileged lookahead supervises action preferences that can be reused without test-time rollouts. Panels (a,b) summarize test-time scaling and environment generalization; (c,d) summarize offline and online actor improvement.}\label{fig:teaser}
\end{figure}
% Curated arXiv narrative based on Overleaf e16bade. Existing submission prose is preserved where possible.

\section{Introduction}
\label{sec:intro}

An agent's success depends not only on the actions it can generate, but also on which actions it chooses to execute. Consider a web agent completing an online form. It might immediately submit the form, inspect a missing prerequisite, or navigate to a related page. Each action may appear reasonable given the current observation, yet their consequences can differ substantially. An apparently productive action may lead to a dead end, while an information-gathering step may enable eventual success. Effective agents must therefore evaluate actions not just by their plausibility, but by how they affect future task completion.

Learning to evaluate actions presents a fundamental challenge: \textit{their consequences are unknown before execution}. Existing approaches, including process reward models (PRMs), estimate action quality through progress checklists~\cite{chae2026web}, learned action values~\cite{bire2026best}, or reasoned comparisons~\cite{zhang2026webarbiter}. These methods must infer downstream consequences without observing them. Alternatively, an agent can explicitly look ahead by executing candidate actions and examining their subsequent trajectories.
Such rollouts provide direct evidence about potential outcomes, but repeating them for every candidate at every decision point is computationally expensive. Moreover, some actions, like an item purchase, are difficult to undo.

We introduce \textbf{Action Decision Models (ADMs)}, which compare candidate actions using the current context (Fig.~\ref{fig:teaser}). We train them with \emph{privileged lookahead}: a teacher examines short continuations of competing actions, and a student learns the teacher's preferences without seeing those continuations. This builds on lookahead-based learning, including Rollout Classification Policy Iteration~\cite{lagoudakis2003approximate} and Expert Iteration~\cite{anthony2017thinking}, for visual computer-use agents. Unlike Q-learning and value-function methods~\cite{dayan1992q,mnih2015human,bai2025digi,bire2026best}, ADMs learn relative preferences among candidate actions rather than absolute expected returns. The learned preferences require no environment rollouts at test time and can guide both action decisions and actor training.

Realizing this introduces two technical challenges. First, supervision must reflect downstream consequences rather than immediate plausibility. We roll out competing actions from the same state for a few steps and give their partial trajectories to a teacher. Second, the student must learn these preferences without access to the future. We train it using only the current context and candidates. Unlike prior studies centered on reranking or selector-style PRM accuracy, we examine how the resulting action preferences support both test-time scaling and actor improvement, and study the effects of supervision, architecture, efficiency, and environment.

ADMs improve both decisions and actor policies across computer-use tasks. For test-time scaling, ADM-4B improves mean success by over 5\% with local browsers and 7.2\% under stealth browsers, including about 10\% on WebVoyager. Compact ADMs retain this benefit: ADM-4M matches ADM-4B\textquotesingle{}s success with about 40\% fewer total inference FLOPs (Fig.~\ref{fig:performance-cost}); mean ADM decision latency is also $32\times$ lower. The formulation also extends beyond web browsing: ADM-4B gains 4.4\% on OSWorld-Verified with Qwen3.5-9B SFT, and improves GiGPO actors by 5.2\% on ALFWorld and 1.6\% on WebShop. Qwen base actors also gain 24.6\% on ALFWorld and 8.2\% on WebShop (Fig.~\ref{fig:beyond-web}). Finally, its preferences improve the actor itself: offline preference learning raises mean success by 5.7\%, while ADM-guided online RL improves Online-Mind2Web success by 6--8\% over outcome-only baselines in a three-run evaluation.

\section{Action Decision Models}
\label{sec:decision-evaluation}

An ADM learns which candidate action to execute. We first define this decision, then describe how lookahead supplies training labels and how the learned preferences support test-time scaling and actor improvement.

\subsection{Action Decision Formulation}
\label{sec:formulation}

At each step $t$, an actor receives a task $g$ and interaction history $h_t$, including the current environment observation. We denote this state by $s_t=(g,h_t)$. The actor generates $K$ candidate responses, $\mathcal{A}_t=\{a_t^{(1)},\ldots,a_t^{(K)}\}$, each potentially containing reasoning and an executable action. We use $N=K$ when reporting Best-of-$N$ selection.

An ADM selects among these candidates by estimating their relative preferences:
\begin{equation}
    p_\phi(\cdot\mid s_t,\mathcal{A}_t)
    = f_\phi(s_t,\mathcal{A}_t).
    \label{eq:wdm}
\end{equation}
\begin{equation}
    \hat{k}_t = \arg\max_k
    p_\phi(k\mid s_t,\mathcal{A}_t),
    \qquad
    \hat{a}_t=a_t^{(\hat{k}_t)}.
    \label{eq:wdm-selection}
\end{equation}
ADMs learn relative preferences among available candidates rather than absolute success probabilities.

\subsection{Learning from Privileged Lookahead}
\label{sec:lookahead}

Supervision should reflect downstream task utility, not just immediate plausibility. For each decision state $s_t$ visited by a frozen actor, we execute each candidate action and collect $H$ future states, giving privileged evidence $\mathcal{E}_t=\{(s_{t+1}^{(k)},\ldots,s_{t+H}^{(k)})\}_{k=1}^{K}$ (Fig.~\ref{fig:teaser}). Each future state includes the intervening action history. A \textit{pre-execution} teacher sees only the current context and candidates; a \textit{lookahead} teacher additionally sees these future states. The horizon $H$ includes the candidate's immediate effect and $H-1$ frozen-actor continuation steps, so $H=1$ uses only the immediate outcome.

A teacher evaluates the candidate actions using both the current context and their future continuations:
\begin{equation}
    k_t^* =
    \mathcal{T}\left(
        s_t,\mathcal{A}_t,
        \mathcal{E}_t
    \right),
    \label{eq:lookahead_teacher}
\end{equation}
where $\mathcal{T}$ is the teacher's decision procedure and its preferred candidate supplies the label $a_t^+=a_t^{(k_t^*)}$.

\paragraph{Distilling future-informed preferences.}
\label{sec:lookahead_distillation}

The student ADM $f_\phi$ predicts the teacher's selected action from $(s_t,\mathcal{A}_t)$ alone. Future evidence $\mathcal{E}_t$ is available only to the labeling teacher.

Given a dataset of teacher decisions
$\mathcal{D}_{\mathrm{LA}}=
\{(s_t,\mathcal{A}_t,k_t^*)\}$,
we minimize categorical cross-entropy:
\begin{equation}
    \mathcal{L}_{\mathrm{ADM}}
    =-\sum_{k=1}^{K} y_{t,k}\log p_\phi(k\mid s_t,\mathcal{A}_t).
    \label{eq:wdm-training}
\end{equation}
Here, $y_{t,k}=1$ for the teacher-selected candidate and $0$ for others, except that candidates executing the same action share the probability equally (e.g., two equivalent clicks each receive $0.5$; Appendix~\ref{sec:comparison-protocols}).

This \textit{amortizes lookahead}: alternative futures are simulated during supervision generation, while the student selects actions directly from the current context at test time.

\earlyrolloutsupervision

\subsection{Applications of ADMs}
\label{sec:adm-applications}

Learned action preferences support two main applications. For \emph{test-time scaling}, the ADM selects among a frozen actor's candidates, improving decisions without updating the actor (Section~\ref{sec:learning}). For \emph{actor improvement}, the same preferences supervise offline learning or provide online RL rewards (Section~\ref{sec:policy-improvement}). Offline, selected and rejected actions form preference pairs for direct preference optimization (DPO)~\cite{rafailov2023direct} or its likelihood-regularized variant (RPO)~\cite{pang2024iterative,liu2024provably}. Online, agreement with the ADM provides action rewards that complement task outcomes.

\section{Test-time Scaling with ADMs}
\label{sec:learning}

We first test whether choosing among candidate actions improves performance and cost, using API models and then learned ADMs. We next examine the supervision and capacity needed to learn effective preferences, before testing the formulation in other environments.

\subsection{Training Data and Models}
\label{sec:training-setup}

\paragraph{Data and supervision.}
Our actor is OpenWebRL-SFT-4B (SFT-4B)~\cite{yang2026openwebrl}, based on Qwen3-VL~\cite{bai2025qwen3}. Training tasks come from OpenWebRL's SFT and RL pools, disjoint from evaluation benchmarks. The full dataset trains the deployed ADMs and contains 20.5K five-action sets from 2.3K states and 896 tasks, formed from 80 sampled proposals per state. Teachers are GPT-5.5~\cite{openai2026gpt55} and GPT-6 Luna~\cite{openai2026solluna}, under pre-execution and $H=4$ lookahead conditions without final answers or terminal judge labels. A separately collected 1.7K-state subset supports controlled supervision comparisons: each state has 2--5 distinct actions and eight complete continuations per action. Dataset-specific splits and teacher coverage appear in Appendix~\ref{sec:comparison-protocols}.

\paragraph{Default decoder ADM.}
We instantiate $f_\phi$ with a separate 4B-parameter decoder, \textbf{ADM-Decoder-4B} (\textbf{ADM-4B}), which reads the current task history and candidate responses and predicts the selected index. It starts from the SFT-4B checkpoint with rank-32 LoRA~\cite{hu2022lora}. Its training mixture combines GPT-5.5 lookahead-labeled action sets with text-only WebArbiter SFT pairs~\cite{zhang2026webarbiter}. We use this model for the main comparisons.

\paragraph{Compact-head ablations.}
\label{sec:adm_architectures}
To test whether useful preferences require a separate decoder, we also train heads on frozen SFT-4B representations from layers 18, 27 and 36 (of 36), optimizing Eq.~\ref{eq:wdm-training}. These heads reuse actor features to score candidates without a second backbone. We call the 4M and 23M implementations \textbf{ADM-Head-4M} and \textbf{ADM-Head-23M}, abbreviated \textbf{ADM-4M} and \textbf{ADM-23M}. ADM-23M fixes head capacity for supervision comparisons; ADM-4M tests compact deployment. Appendix~\ref{sec:comparison-protocols} gives architecture and training details.

\subsection{Evaluation Setup}
\label{sec:setup}

\paragraph{Decision protocol.}
The frozen SFT-4B actor uses top-$p$ decoding ($T=1.0$, $p=0.9$). Actor-only runs execute one sampled action ($N=1$); ADM-guided runs sample $N=5$ candidates with the same settings and execute the ADM's choice. For the repeated-rollout subset, the first three continuations after each candidate supply empirical success estimates $\hat Q(s,a)$ for the \textit{Oracle} label, $\arg\max_a\hat Q(s,a)$. The remaining five evaluate teacher-selected actions on disjoint held-out outcomes, excluding invalid outcomes (Fig.~\ref{fig:offline-evaluation}). Oracle-trained students receive the same pre-execution inputs as other students; the lookahead teacher instead compares short, partial continuations. Additional WebPRMBench decision-accuracy evaluations are detailed in Appendix~\ref{sec:additional-comparisons}.

\paragraph{Benchmarks.}
We evaluate WebVoyager~\cite{he2024webvoyager}, Online-Mind2Web (OM2W)~\cite{xue2025illusion}, and DeepShop~\cite{lyu2025deepshop}, totaling 1,045 tasks. OpenWebRL actors use Qwen3-VL backbones~\cite{bai2025qwen3}, and our API actors include GPT-6 Sol, Luna~\cite{openai2026solluna}, and GPT-6.1 Sol~\cite{openai2026sol61}. BrowserCode API, local-browser, and stealth-browser results are reported separately, with same-day actor-only runs where feasible. Unless specified otherwise, OM2W uses GPT-5.6 Terra~\cite{openai2026terra}, OpenAI\textquotesingle{}s listed replacement for the deprecated o4-mini judge~\cite{openai2026deprecations}, whereas WebVoyager and DeepShop use GPT-4o~\cite{openai2024gpt4o}. Run counts accompany the results.
% \zixian{Suggest moving the API-actor model list and same-day evaluation detail to Appendix~\ref{sec:comparison-protocols}; retain the benchmark definitions, task count, browser settings, and default judges here.}

We evaluate OSWorld-Verified~\cite{xie2024osworld,xie2025osworldverified} on 361 tasks per method, alongside ALFWorld~\cite{shridhar2021alfworld} and WebShop~\cite{yao2022webshop}. Actors are Qwen3.5-9B and Qwen3.5-4B~\cite{qwen2026qwen359b,qwen2026qwen354b}, with additional GiGPO-trained actors on ALFWorld and WebShop~\cite{feng2026group}.

\paragraph{Metrics and efficiency.}
We report task success per benchmark and as an equally weighted mean. Cost metrics include total actor and ADM parameters and inference FLOPs, model time per task, and ADM decision latency; model time excludes browser execution (Fig.~\ref{fig:performance-cost}). API comparisons also report monetary cost, browser steps, and task latency. In tables, bold and underline mark the best and second-best success or cost. Gains written in \% are absolute percentage-point differences. Error bars show 95\% confidence intervals, which for RL repetitions are pointwise. Each point represents a separate system in the success--cost comparison. Detailed protocols and resampling procedures appear in Appendices~\ref{sec:comparison-protocols} and~\ref{sec:additional-online-results}.

\subsection{ADMs Improve Success on Web Tasks}
\label{sec:results}
\label{sec:online_eval}
\label{sec:decision-quality}
\label{sec:decision_eval}

\paragraph{Better action decisions improve a frozen actor beyond majority voting.} Adding ADM-4B to SFT-4B raises mean success by 7.2\% under stealth browsers, including about 10\% on WebVoyager, and by 5.8\% with local browsers (Table~\ref{tab:benchmark-transfer}). It also beats majority voting on all three benchmarks, with a 5.2\% higher mean success rate. The benefit therefore goes beyond choosing the most frequent candidate.

\begin{table}[!htbp]% RL 8B stealth source: https://github.com/zixianma/OpenWebRL/blob/47751d166130569229b45a718142ee5e2266dc72/openwebrl/docs/arm_results/rl_integration/selection-rl8b-stealth-20261112.json
\begin{minipage}[t]{\textwidth}
\centering\reportmaintablestyle
\newcommand{\wdmscore}[2]{\makebox[2.1em][l]{#1}\hspace{2pt}\makebox[3.2em][l]{\tablegain{#2}}}
\newcommand{\wdmbase}[1]{\makebox[2.1em][l]{#1}\hspace{2pt}\makebox[3.2em][l]{}}
\begin{tabularx}{\textwidth}{@{}l*{3}{>{\raggedright\arraybackslash}X}l@{}}
\toprule
System & WebVoyager & OM2W & DeepShop & Mean (\%) \\
\midrule
\rowcolor{gray!15}
\multicolumn{5}{@{}l}{\emph{Single actors ($N=1$)}} \\
\multicolumn{5}{c}{\scriptsize\emph{100 steps; Browserbase}} \\[0pt]
% \multicolumn{2}{l}{MolmoWeb-4B~\cite{gupta2026molmoweb}} & \wdmbase{75.2} & \wdmbase{31.3} & \wdmbase{35.6} & \wdmbase{47.4} \\
\multicolumn{1}{@{}l}{MolmoWeb-8B~\cite{gupta2026molmoweb}} & \wdmbase{78.2} & \wdmbase{35.3} & \wdmbase{42.3} & \wdmbase{51.9} \\
\multicolumn{1}{@{}l}{Fara-7B~\cite{awadallah2025fara}} & \wdmbase{73.5} & \wdmbase{34.1} & \wdmbase{26.2} & \wdmbase{44.6} \\
% \multicolumn{2}{l}{Fara1.5-9B~\cite{awadallah2026fara15}} & \wdmbase{86.6} & \wdmbase{63.4} & \wdmbase{---} & \wdmbase{---} \\
\cmidrule(lr){1-5}
\multicolumn{5}{c}{\scriptsize\emph{30 steps; Browser-Use Stealth Browsers}} \\[0pt]
% \multicolumn{2}{l}{Qwen3-VL-4B-Thinking~\cite{yang2026openwebrl}} & \wdmbase{52.6} & \wdmbase{32.0} & \wdmbase{33.3} & \wdmbase{39.3} \\
\multicolumn{1}{@{}l}{Qwen3-VL-8B-Thinking~\cite{yang2026openwebrl}} & \wdmbase{61.3} & \wdmbase{38.7} & \wdmbase{44.0} & \wdmbase{48.0} \\
% \multicolumn{2}{l}{OpenWebRL-4B-SFT~\cite{yang2026openwebrl}} & \wdmbase{60.2} & \wdmbase{47.0} & \wdmbase{48.7} & \wdmbase{52.0} \\
% \multicolumn{2}{l}{OpenWebRL-4B-RL~\cite{yang2026openwebrl}} & \wdmbase{74.1} & \wdmbase{67.0} & \wdmbase{64.0} & \wdmbase{68.4} \\
\multicolumn{1}{@{}l}{OpenWebRL-8B-SFT~\cite{yang2026openwebrl}} & \wdmbase{66.2} & \wdmbase{54.0} & \wdmbase{50.0} & \wdmbase{56.7} \\
% \multicolumn{2}{l}{OpenWebRL-8B-RL~\cite{yang2026openwebrl}} & \wdmbase{73.8} & \wdmbase{67.0} & \wdmbase{65.3} & \wdmbase{68.7} \\
% \cmidrule(lr){1-6}
% \multicolumn{6}{c}{\scriptsize\emph{30 steps; Local browsers}} \\[0pt]
% \multicolumn{2}{l}{\textcolor{gray}{GPT-6 Sol (BrowserCode)$^{\dagger}$}} & \textcolor{gray}{\wdmbase{83.7}} & \textcolor{gray}{\wdmbase{61.3}} & \textcolor{gray}{\wdmbase{78.0}} & \textcolor{gray}{\wdmbase{74.3}} \\
% \multicolumn{2}{l}{\textcolor{gray}{GPT-6 Luna$^{\dagger}$}} & \textcolor{gray}{\wdmbase{82.5}} & \textcolor{gray}{\wdmbase{60.7}} & \textcolor{gray}{\wdmbase{82.0}} & \textcolor{gray}{\wdmbase{75.1}} \\
% \multicolumn{2}{l}{Kev-4B~\cite{palmer2026kev}} & & & & \\
% \multicolumn{2}{l}{\textcolor{gray}{Jev 1.13.0 (jev-ultrafast)$^{\dagger}$}~\cite{browseruse2026jevultrafast}} & \textcolor{gray}{\wdmbase{10.3}} & \textcolor{gray}{\wdmbase{6.0}} & \textcolor{gray}{\wdmbase{10.7}} & \textcolor{gray}{\wdmbase{9.0}} \\
\midrule
\rowcolor{gray!15}
\multicolumn{5}{@{}l}{\emph{Actor + ADMs ($N=5$)}} \\
\multicolumn{5}{c}{\scriptsize\emph{30 steps; Browser-Use Stealth Browsers}} \\[-3pt]
\multicolumn{1}{@{}l}{SFT-4B$^{\mathrm{r},\dagger}$} & \wdmbase{62.9} & \wdmbase{51.0} & \wdmbase{42.7} & \wdmbase{52.2} \\
\rowcolor{UWReportLavender}
\multicolumn{1}{@{}l}{\textbf{+ ADM-4B$^{\dagger}$}} & \wdmscore{\underline{72.8}}{+9.9} & \wdmscore{\underline{56.7}}{+5.7} & \wdmscore{\underline{48.7}}{+6.0} & \wdmscore{\underline{59.4}}{+7.2} \\
\multicolumn{1}{@{}l}{RL 8B$^{\mathrm r}$} & \wdmbase{75.9} & \wdmbase{59.8} & \wdmbase{57.8$^\star$} & \wdmbase{64.5} \\
\rowcolor{UWReportLavender}
\multicolumn{1}{@{}l}{\textbf{+ ADM-4B}} & \wdmscore{\textbf{80.0}}{+4.1} & \wdmscore{\textbf{62.6}}{+2.8} & \wdmscore{\textbf{63.3}$^\star$}{+5.5} & \wdmscore{\textbf{68.6}}{+4.1} \\
\cmidrule(lr){1-5}
\multicolumn{5}{c}{\scriptsize\emph{30 steps; Local browsers}} \\[-3pt]
\multicolumn{1}{@{}l}{SFT-4B$^{\mathrm{r},\ddagger}$} & \wdmbase{47.1} & \wdmbase{28.9} & \wdmbase{43.8} & \wdmbase{39.9} \\
% \multicolumn{1}{@{}l}{+ Random$^{\ddagger}$} & \wdmscore{43.7}{-3.4} & \wdmscore{33.5}{+4.6} & \wdmscore{35.3}{-8.5} & \wdmscore{37.5}{-2.4} \\
\multicolumn{1}{@{}l}{+ Majority vote$^{\ddagger}$} & \wdmscore{44.3}{-2.8} & \wdmscore{35.2}{+6.3} & \wdmscore{42.1}{-1.7} & \wdmscore{40.5}{+0.6} \\
\multicolumn{1}{@{}l}{+ Best-of-Q-3B$^{\ddagger}$~\cite{bire2026best}} & \wdmscore{42.1}{-5.0} & \wdmscore{29.4}{+0.5} & \wdmscore{42.4}{-1.4} & \wdmscore{38.0}{-1.9} \\
\multicolumn{1}{@{}l}{+ PRO-CUA-4B$^{\ddagger}$~\cite{he2026pro}} & \wdmscore{39.3}{-7.8} & \wdmscore{28.3}{-0.6} & \wdmscore{41.6}{-2.2} & \wdmscore{36.4}{-3.5} \\
\multicolumn{1}{@{}l}{+ WebDreamer-7B$^{\ddagger}$~\cite{gu2024your}} & \wdmscore{43.9}{-3.2} & \wdmscore{30.7}{+1.8} & \wdmscore{45.1}{+1.3} & \wdmscore{39.9}{+0.0} \\
\multicolumn{1}{@{}l}{+ WebArbiter-7B$^{\ddagger}$~\cite{zhang2026webarbiter}} & \wdmscore{43.0}{-4.1} & \wdmscore{29.7}{+0.8} & \wdmscore{29.6}{-14.2} & \wdmscore{34.1}{-5.8} \\
% \multicolumn{2}{l}{\quad + Kev-27B$^{\dagger}$~\cite{palmer2026kev}} & \wdmbase{---} & \wdmscore{40.7}{+8.2} & \wdmbase{---} & \wdmbase{---} \\
\multicolumn{1}{@{}l}{+ Kev-4B$^{\dagger}$~\cite{palmer2026kev}} & \wdmscore{42.5}{-4.6} & \wdmscore{31.3}{+2.4} & \wdmscore{43.3}{-0.5} & \wdmscore{39.1}{-0.8} \\
% \multicolumn{2}{l}{\quad + our ADM-4B} & \wdmscore{52.0}{+6.9} & \wdmscore{35.8}{+5.1} & \wdmscore{\textbf{50.9}}{+8.0} & \wdmscore{46.2}{+6.6} \\
\rowcolor{UWReportLavender}
\multicolumn{1}{@{}l}{\textbf{+ ADM-4B$^{\ddagger}$}} & \wdmscore{\textbf{51.0}}{+3.9} & \wdmscore{\textbf{37.3}}{+8.4} & \wdmscore{\textbf{48.9}}{+5.1} & \wdmscore{\textbf{45.7}}{+5.8} \\
\multicolumn{1}{@{}l}{\textcolor{gray}{+ Jev 1.13.0$^{\dagger}$}~\cite{typesafe2026jev}} & \textcolor{gray}{\wdmscore{48.4}{+1.3}} & \textcolor{gray}{\wdmscore{38.7}{+9.8}} & \textcolor{gray}{\wdmscore{50.7}{+6.9}} & \textcolor{gray}{\wdmscore{45.9}{+6.0}} \\
\multicolumn{1}{@{}l}{\textcolor{gray}{+ GPT-6.1 Sol$^{\dagger}$}} & \textcolor{gray}{\wdmscore{58.0}{+10.9}} & \textcolor{gray}{\wdmscore{45.7}{+16.8}} & \textcolor{gray}{\wdmscore{46.0}{+2.2}} & \textcolor{gray}{\wdmscore{49.9}{+10.0}} \\
% \multicolumn{2}{l}{\textcolor{gray}{\quad + GPT-6 Luna ADM$^{\dagger}$}} & \textcolor{gray}{\wdmscore{51.4}{-5.1}} & \textcolor{gray}{\wdmscore{48.0}{+9.7}} & \textcolor{gray}{\wdmscore{47.3}{-10.5}} & \textcolor{gray}{\wdmscore{48.9}{-2.0}} \\
\cmidrule(lr){1-5}
\multicolumn{1}{@{}l}{\textcolor{gray}{Jev 1.13.0 (jev-ultrafast)$^{\dagger}$}} & \textcolor{gray}{\wdmbase{10.3}} & \textcolor{gray}{\wdmbase{6.0}} & \textcolor{gray}{\wdmbase{10.7}} & \textcolor{gray}{\wdmbase{9.0}} \\
\multicolumn{1}{@{}l}{\textcolor{gray}{+ ADM-4B$^{\dagger}$}} & \textcolor{gray}{\wdmscore{20.3}{+10.1}} & \textcolor{gray}{\wdmscore{10.7}{+4.7}} & \textcolor{gray}{\wdmscore{20.0}{+9.3}} & \textcolor{gray}{\wdmscore{17.0}{+8.0}} \\
% The RL-8B summary is included in the actor + ADM panel above.
% Protocol-specific rows retained here as provenance for the starred summary.
% \multicolumn{6}{l}{\emph{OpenWebRL-RL-8B (Qwen3VL-8B); 30 steps}} \\
% Stealth browsers & Actor$^{\mathrm r,\dagger}$ & \wdmbase{75.9} & \wdmbase{59.8} & \wdmbase{46.3} & \wdmbase{60.7} \\
%  & \textbf{+ our ADM-4B$^{\dagger}$} & \wdmscore{\textbf{80.0}}{+4.1} & \wdmscore{\textbf{62.6}}{+2.8} & \wdmscore{\textbf{47.5}}{+1.2} & \wdmscore{\textbf{63.4}}{+2.7} \\
% Local browsers & Actor$^{\mathrm r,\ddagger}$ & \wdmbase{56.5} & \wdmbase{38.3} & \wdmbase{57.8} & \wdmbase{50.9} \\
%  & \textbf{+ our ADM-4B$^{\ddagger}$} & \wdmscore{\textbf{58.8}}{+2.3} & \wdmscore{\textbf{41.9}}{+3.6} & \wdmscore{\textbf{63.3}}{+5.6} & \wdmscore{\textbf{54.7}}{+3.8} \\
% Per-benchmark maxima use stealth WV/OM2W and local DeepShop in both rows.
% Means are recomputed from displayed maxima: actor 64.5; ADM 68.6.
% Starred gains subtract displayed summaries: +4.1, +2.8, +5.5, +4.1 pp.
% \multicolumn{2}{l}{OpenWebRL-RL-8B (Qwen3VL-8B)$^{\mathrm r,\star}$} & \wdmbase{75.9} & \wdmbase{59.8} & \wdmbase{57.8} & \wdmbase{64.5} \\
% \multicolumn{2}{l}{\textbf{\quad + our ADM-4B$^{\star}$}} & \wdmscore{\textbf{80.0}}{+4.1} & \wdmscore{\textbf{62.6}}{+2.8} & \wdmscore{\textbf{63.3}}{+5.5} & \wdmscore{\textbf{68.6}}{+4.1} \\
\bottomrule
\end{tabularx}
\captionof{table}{\textbf{Web-task performance.} Adding ADM-4B improves SFT-4B mean success by 7.2\% under stealth browsers and 5.8\% with local browsers. SFT-4B denotes OpenWebRL-SFT-4B; gray marks API models; $^{\mathrm r}$: reproduced actors; $^\dagger$: one run (API/stealth cost limits); $^\ddagger$: three-run means. RL 8B uses one stealth-browser run for WebVoyager/OM2W and three local-browser runs for DeepShop ($^\star$).}
\label{tab:benchmark-transfer}
\end{minipage}
\end{table}

API models provide complementary evidence for this scaling strategy. Using GPT-6 Luna to compare candidates extends the Pareto frontier beyond single-call scaling across API cost, browser steps, and latency (Fig.~\ref{fig:api-cost}). Our trained ADMs provide a cheaper, more efficient alternative to querying the teacher model at every step, with compact heads reusing actor features to further reduce decision cost (Fig.~\ref{fig:performance-cost}). Appendix~\ref{sec:additional-comparisons} gives WebPRMBench rankings, matched WebArbiter comparisons, and further baseline analyses.

\earlyapiscale

\subsection{Lookahead Improves ADM Decision Quality}
\label{sec:supervision-results}

\paragraph{Lookahead produces useful preferences that compact models can learn.} With actor features and architecture fixed, privileged lookahead improves teacher decisions and the students trained to reproduce them without future observations (Fig.~\ref{fig:evidence-gains}). The examples in Fig.~\ref{fig:lookahead-examples} illustrate why future evidence matters: $H=1$ resolves the Netflix task, while identifying the successful arXiv search requires $H=4$. This connects better supervision to stronger deployed decisions without additional test-time rollouts.

\FloatBarrier
\earlylookaheadexamples

\lookaheadevidence

\enlargethispage{\baselineskip}
\subsection{Compact Heads Enable Efficient Action Decisions}
\label{sec:compact-results}

\noindent\textbf{ADM-4M matches web success with 40\% lower total inference FLOPs.} Both systems reach 45.7\% mean success while combined actor and ADM computation drops from 1.42 to 0.85 PFLOPs per task in the plotted comparison (Fig.~\ref{fig:performance-cost}). Reusing actor features avoids the separate decoder pass. Mean ADM decision latency also falls from 474 to 15\,ms (about $32\times$); actor generation and browser execution still contribute to end-to-end latency. Lookahead improves every tested head size, with the 4M head achieving the highest success in this ablation (Fig.~\ref{fig:head-size-ablation}). Appendix~\ref{sec:additional-comparisons} provides additional comparisons, and Appendix~\ref{sec:comparison-protocols} details compute costs.

\efficiencyevidence

\Needspace{4\baselineskip}
\subsection{ADMs Improve Success beyond Web Browsing}
\label{sec:generalization-results}

\paragraph{The ADM formulation also improves actors in other computer-use environments.} Qwen3.5-9B SFT with ADM-4B reaches 60.1\% success on OSWorld-Verified, a 4.4\% gain over the actor. On WebShop, ADM-4B raises the GiGPO-trained actor's success from 40.2\% to 41.8\% (+1.6\%); it also improves GiGPO on ALFWorld by 5.2\%, complementing an already RL-trained policy. Qwen3.5-4B base actors gain 8.2\% on WebShop and 24.6\% on ALFWorld (Fig.~\ref{fig:beyond-web}). Each ADM is trained on its own environment, demonstrating the formulation's breadth rather than zero-shot transfer. Appendix~\ref{sec:additional-comparisons} provides detailed results.

\transferevidence

\section{Actor Policy Improvement with ADMs}
\label{sec:policy-improvement}
\label{sec:actor_training}

The preceding experiments use ADM preferences to choose actions while keeping the actor frozen. We now ask whether the actor can learn from those preferences directly. Offline training increases the likelihood of preferred actions; online rewards reinforce agreement with the ADM during exploration.

\subsection{Offline Preference Learning Improves Actor Success}
\label{sec:offline-policy-improvement}

\paragraph{Setup.}
Successful ADM-guided trajectories provide two kinds of supervision: complete demonstrations and step-level comparisons between selected and rejected actions. We train DPO~\cite{rafailov2023direct} and RPO~\cite{pang2024iterative,liu2024provably} on step-level preference pairs; filtered SFT on the demonstrations is reported in Appendix~\ref{sec:additional-offline-results}. As a naive baseline, teacher SFT continues fine-tuning on successful trajectories from Qwen3-VL-235B-A22B-Thinking, following OpenWebRL's SFT setup~\cite{yang2026openwebrl}. We evaluate on the three web benchmarks using the same setup described in Section~\ref{sec:setup} (Table~\ref{tab:offline-transfer-main}).

\paragraph{Preference objectives.}
Each pair contains a state $s_t$, the ADM-chosen response $\hat a_t$, and a rejected response $a_t^-$ with a different executable action. With policy $\pi_\theta$, frozen SFT-4B reference $\pi_{\mathrm{ref}}$, and preference scale $\beta$, DPO minimizes the per-pair loss
\begin{equation}
\mathcal L_{\mathrm{DPO}} = -\log\sigma\!\left(\beta\left[\log\frac{\pi_\theta(\hat a_t\mid s_t)}{\pi_{\mathrm{ref}}(\hat a_t\mid s_t)}-\log\frac{\pi_\theta(a_t^-\mid s_t)}{\pi_{\mathrm{ref}}(a_t^-\mid s_t)}\right]\right),
\label{eq:dpo}
\end{equation}
where $\sigma$ is the logistic sigmoid and response log-probabilities sum over reasoning and tool-call tokens. RPO adds a length-normalized likelihood term with weight $\lambda$,
\begin{equation}
\mathcal L_{\mathrm{RPO}} = \mathcal L_{\mathrm{DPO}} + \lambda\,m\,\frac{-\log\pi_\theta(\hat a_t\mid s_t)}{|\hat a_t|},
\label{eq:rpo}
\end{equation}
where $|\hat a_t|$ counts response tokens and $m=1$ for pairs from successful episodes and $0$ otherwise. Failed episodes therefore contribute only the preference term; successful episodes also reinforce the chosen response directly. Training settings and data variants are detailed in Appendix~\ref{sec:additional-offline-results}.

\par\addvspace{1.3ex plus .3ex}%
\sbox{\offlineimprovementbox}{%
\begin{minipage}{\linewidth}
\begin{minipage}[t]{.34\linewidth}\vspace{0pt}
\titlespacing*{\paragraph}{0pt}{0pt}{.6em}%
\paragraph{Preference training improves the actor.} DPO and RPO reach 42.1\% and 45.1\% mean success versus 39.4\% for SFT-4B (Table~\ref{tab:offline-transfer-main}). RPO improves on DPO by 3.0\%, retaining the chosen action as a direct likelihood target. Appendix~\ref{sec:additional-offline-results} gives the filtered-SFT comparison and further ablations.\par
\end{minipage}\hfill
\begin{minipage}[t]{.64\linewidth}\vspace{0pt}\centering
\renewenvironment{table}[1][]{\ignorespaces}{\ignorespacesafterend}%
\captionsetup{type=table,font=footnotesize,width=\linewidth}%
\begin{table}[!t]
\centering\reportmaintablestyle
\setlength{\tabcolsep}{4pt}
\renewcommand{\arraystretch}{1.15}
\begin{tabularx}{\linewidth}{@{}l*{3}{>{\raggedright\arraybackslash}X}l@{}}
\toprule
Variant & WebVoyager & OM2W & DeepShop & Mean (\%) \\
\midrule
SFT-4B & 41.5 & 30.7 & \underline{46.0} & 39.4 \\
Teacher SFT & 43.7\hspace{2pt}\tablegain{+2.2} & 33.3\hspace{2pt}\tablegain{+2.6} & 41.3\hspace{2pt}\tablegain{-4.7} & 39.4\hspace{2pt}\tablegain{+0.0} \\
\midrule
\rowcolor{gray!15}
\multicolumn{5}{@{}l}{\emph{ADM-4B: Policy Distillation}} \\
DPO & \underline{44.2}\hspace{2pt}\tablegain{+2.7} & \underline{36.0}\hspace{2pt}\tablegain{+5.3} & \underline{46.0}\hspace{2pt}\tablegain{+0.0} & \underline{42.1}\hspace{2pt}\tablegain{+2.7} \\
\rowcolor{UWReportLavender}
\textbf{RPO} & \textbf{46.1}\hspace{2pt}\tablegain{+4.6} & \textbf{39.3}\hspace{2pt}\tablegain{+8.6} & \textbf{50.0}\hspace{2pt}\tablegain{+4.0} & \textbf{45.1}\hspace{2pt}\tablegain{+5.7} \\
\bottomrule
\end{tabularx}
\caption{\textbf{Offline policy improvement.} RPO leads with a 5.7\% mean gain. Teacher SFT uses successful Qwen3-VL-235B-A22B-Thinking trajectories.}
\label{tab:offline-transfer-main}
\end{table}

\end{minipage}
\end{minipage}}%
\Needspace{\dimexpr\ht\offlineimprovementbox+\dp\offlineimprovementbox+\baselineskip\relax}%
\noindent\usebox{\offlineimprovementbox}\par

\subsection{Online Reinforcement Learning Improves with ADM Reward}
\label{sec:online-policy-improvement}

\paragraph{Setup.}
We use ADM feedback to rescue all-failure groups on harder tasks. Outcome-only rewards give these trajectories zero group-relative advantage; action preferences can distinguish their decisions even when no trajectory succeeds. Let $A_t$ be the outcome advantage, $a_t$ the executed candidate entry, and $\hat a_t$ the ADM-selected entry from Eq.~\ref{eq:wdm-selection}. At a labeled turn with $K$ candidates, we use
\begin{equation}
  A'_t=A_t+\beta
    \left(\mathbf 1[a_t=\hat a_t]-\frac{1}{K}\right),
  \label{eq:wdm-rl}
\end{equation}
with $\beta=0.5$ so outcome reward remains dominant. Agreement receives a positive bonus and disagreement a negative one; unlabeled turns retain $A_t$. We compare with outcome-only controls using 48 and 56 groups. Appendix~\ref{sec:additional-online-results} specifies candidate-index agreement, failure-group sampling, and label eligibility.

\paragraph{ADM preferences improve the actor through online RL.} ADM-guided RL improves three-run OM2W success by 6--8\% over outcome-only training and maintains a higher validation trend (Fig.~\ref{fig:rl-curves}b,c). This supports using action preferences as feedback when outcome rewards alone provide no within-group distinction. Reduced repetition across thresholds of two to five identical actions provides complementary behavioral evidence (panel d), without establishing that it causes higher success. Appendix~\ref{sec:additional-online-results} gives the repetition analysis and reward ablations.

\onlineimprovementevidence

\FloatBarrier
\section{Related Work}
\label{sec:related_work}

\noindent\textbf{Computer-use agents.}
Visual agents such as WebVoyager~\cite{he2024webvoyager}, UI-TARS~\cite{qin2025ui}, MolmoWeb~\cite{gupta2026molmoweb}, and Fara~\cite{awadallah2025fara,awadallah2026fara} interact with interfaces through screenshots and actions. OpenWebRL~\cite{yang2026openwebrl} trains web agents with online RL. Our evaluation spans WebVoyager, Online-Mind2Web, DeepShop, OSWorld, ALFWorld, and WebShop~\cite{he2024webvoyager,xue2025illusion,lyu2025deepshop,xie2024osworld,shridhar2021alfworld,yao2022webshop}.

\noindent\textbf{Action evaluation and decision models.}
Process reward models (PRMs) provide intermediate feedback for reasoning~\cite{lightman2024let,wang2024math,setlur2025rewarding} and interactive agents. Web-Shepherd~\cite{chae2026web} evaluates action quality, while WebArbiter~\cite{zhang2026webarbiter} compares candidates using accessibility trees. Value-based methods, including Q-learning~\cite{dayan1992q,mnih2015human}, Digi-Q~\cite{bai2025digi}, and Best-of-Q~\cite{bire2026best}, instead estimate action values to guide selection. Jev~\cite{typesafe2026jev} returns structured choices and scores for general-purpose decisions. ADMs learn preferences reusable for both decisions and actor improvement.

\noindent\textbf{Learning from future consequences.}
Gated Hindsight Distillation (GHD)~\cite{li2026next} distills next-observation feedback from successful demonstrations into a GUI actor. ADMs instead compare competing actions' multi-step continuations to train a separate decision model. WebDreamer~\cite{gu2024your} and Discriminative World Models~\cite{li2026discriminative} use predicted futures for test-time selection. Rollout Classification Policy Iteration~\cite{lagoudakis2003approximate} and Expert Iteration~\cite{anthony2017thinking} use expensive lookahead to train policies. ADMs apply this principle to visual computer use, distilling comparisons of short, partial rollouts into reusable preferences without test-time lookahead.

\Needspace{5\baselineskip}
\section{Discussion and Conclusion}
\label{sec:discussion-conclusion}
\label{sec:limitations}

\paragraph{Limitations and Future Work.}
\mbox{\textbf{(1) End-to-end efficiency.}} Compact heads reduce decision cost, but candidate generation and browser interaction still contribute to latency. Ongoing work extends ADMs into standalone actors that generate actions directly.
\mbox{\textbf{(2) Scale of actor improvement.}} Compute constraints limit actor-improvement data and RL iterations; larger offline datasets and longer RL runs would clarify scaling.
\mbox{\textbf{(3) Action sets and supervision.}} Learned ADMs mainly use five-action sets and horizons up to $H=6$; larger sets, longer lookahead, and training-data size and composition ablations remain future work.
\mbox{\textbf{(4) Environment coverage.}} Environment-specific experiments demonstrate generalization, but a unified ADM checkpoint remains future work. Evaluation is mostly digital, with limited simulated household interaction in ALFWorld; broader embodied simulations and physical environments remain to be tested.

\paragraph{Conclusion.}
ADMs distill privileged lookahead into reusable action preferences that improve decisions across computer-use environments without test-time rollouts and support actor improvement through offline preference learning and online RL. Compact 4M heads match the 4B decoder's web success with about 40\% fewer system inference FLOPs. These findings support action decision modeling for more capable and efficient computer-use agents.

\enlargethispage{\baselineskip}
\section*{Acknowledgments}

We thank 2077AI and Ai2 for providing API support. We thank Rulin Shao for project discussions and inspiration for paper writing. We also thank Peter Sushko, Ran Xu, Qianhui Wu, and Jing Yu Koh for discussions about this project and computer-use agent research more broadly.

\FloatBarrier
\clearpage
\appendix
% Appendix-only table layout; the main report and shared submission tables are unchanged.
\ExplSyntaxOn
\tl_new:N \l__adm_appendix_columns_tl
\cs_new_protected:Npn \appendixlefttabular #1#2
  {
    \tl_set:Nn \l__adm_appendix_columns_tl {#2}
    \tl_replace_all:Nnn \l__adm_appendix_columns_tl {r} {l}
    \tl_replace_all:Nnn \l__adm_appendix_columns_tl {c} {l}
    \exp_args:NnV \appendixsavedtabularstar {#1} \l__adm_appendix_columns_tl
  }
\ExplSyntaxOff
\newcommand{\appendixscore}[2]{%
  \makebox[2.5em][l]{#1}\hspace{2pt}\tablegain{#2}}
\newcommand{\appendixtableformat}{%
  \renewenvironment{table}[1][]{\ignorespaces}{\ignorespacesafterend}%
  \renewenvironment{table*}[1][]{\ignorespaces}{\ignorespacesafterend}%
  \setlength{\textwidth}{\linewidth}%
  \captionsetup{type=table,font=footnotesize,width=\linewidth}%
  % Keep tabular* at its requested width; stretch plain tabular to the same width.
  \expandafter\let\expandafter\appendixsavedtabularstar\csname tabular*\endcsname
  \expandafter\let\expandafter\appendixsavedendtabularstar\csname endtabular*\endcsname
  \renewenvironment{tabular*}[2]{%
    \appendixlefttabular{##1}{##2}%
  }{\appendixsavedendtabularstar}%
  \renewenvironment{tabular}[1]{%
    \appendixlefttabular{\linewidth}{@{\extracolsep{\fill}}##1}%
  }{\appendixsavedendtabularstar}%
}
\newenvironment{appendixfulltable}{%
  \begin{table}[!htbp]\centering
  \begin{minipage}{\linewidth}\appendixtableformat
}{%
  \end{minipage}
  \end{table}%
}
\newsavebox{\appendixwrapbox}
\newcommand{\appendixwraptable}[2][.50\textwidth]{%
  \sbox{\appendixwrapbox}{%
    \begin{minipage}{#1}\appendixtableformat #2\end{minipage}}%
  \Needspace{\dimexpr\ht\appendixwrapbox+\dp\appendixwrapbox+2\intextsep+\baselineskip\relax}%
  \begin{wraptable}{r}{#1}\centering\usebox{\appendixwrapbox}\end{wraptable}%
}
% A short discussion and compact table stay in one row when there is too little
% prose to finish a normal wrap before the following subsection heading.
\newsavebox{\appendixrowbox}
\newcommand{\appendixbesidetable}[3][.54\textwidth]{%
  \sbox{\appendixrowbox}{%
    \begin{minipage}{\linewidth}%
    \begin{minipage}[t]{\dimexpr\linewidth-#1-\columnsep\relax}\vspace{0pt}#3\par\end{minipage}\hfill
    \begin{minipage}[t]{#1}\vspace{0pt}\appendixtableformat #2\end{minipage}%
    \end{minipage}}%
  \Needspace{\dimexpr\ht\appendixrowbox+\dp\appendixrowbox+\baselineskip\relax}%
  \noindent\usebox{\appendixrowbox}\par
}

% Report references remain automatic because the main report and appendix compile together.
\setcounter{table}{0}
\renewcommand{\thetable}{A\arabic{table}}
\section*{\texorpdfstring{\fontsize{18}{22}\selectfont Appendix}{Appendix}}
\section{Evaluation Protocols and Implementation Details}
\label{sec:comparison-protocols}

\subsection{Web Benchmarks, Browser Settings, and Judges}
\label{sec:appendix-web-protocols}

Table~\ref{tab:webprmbench} uses released thoughts-plus-actions and judge scores from WebArbiter~\cite{zhang2026webarbiter}; $^\dagger$ marks baseline evaluations with candidate thoughts removed (actions only). The discriminative world-model ranker scores predicted next states~\cite{li2026discriminative}.

Table~\ref{tab:benchmark-transfer} counts invalid episodes as failures for our overall rates. Published OpenWebRL SFT rates retain their official stealth-browser protocol; reproduced OpenWebRL actors use the browser setting named in their panel. The stealth panel uses one evaluation per condition on US-residential browsers. In this table, $^\dagger$ marks a single evaluation run and $^\ddagger$ a three-run mean, independently of browser setting.
The RL 8B stealth evaluations use the default ADM-4B trained on lookahead-labeled action sets and WebArbiter SFT pairs, actor $T=1.0$, top-$p=0.9$, a 4,096-token response cap, and 30 steps. One run per condition covers all three benchmarks with a US-residential proxy; judges are GPT-5.6 Terra for OM2W and GPT-4o for WebVoyager and DeepShop. The RL 8B rows in Table~\ref{tab:benchmark-transfer} combine stealth-browser WebVoyager and OM2W rates with three-run local-browser DeepShop rates, marked $^\star$; their means average these displayed rates. We use local-browser DeepShop results because the US-residential stealth-browser setup reduced performance on its mostly Amazon-based tasks.

Published 100-step MolmoWeb and Fara-7B results use Browserbase-hosted browsers~\cite{gupta2026molmoweb,awadallah2025fara}. Browserbase hosting does not establish whether a specific stealth mode was enabled. The published 30-step Qwen3-VL and OpenWebRL SFT results use Browser-Use Stealth Browsers under the OpenWebRL evaluation protocol~\cite{yang2026openwebrl}.

\subsection{Baseline and API-Agent Configurations}
\label{sec:appendix-baseline-settings}

The 30-step local-browser API-actor runs use BrowserCode for GPT-6 Sol and the jev-ultrafast harness~\cite{browseruse2026jevultrafast} for Jev 1.13.0. In the completed Jev runs, GPT-4.1-mini~\cite{openai2025gpt41} extracts an answer after DONE for benchmark judging. Direct Jev succeeds on 61/595 WebVoyager, 18/300 OM2W, and 16/150 DeepShop tasks. With ADM-4B selecting from Jev\textquotesingle{}s five highest-ranked actions, Jev executes the chosen action and succeeds on 121/595, 32/300, and 30/150 tasks, respectively. Both conditions are single runs; gains use the unrounded direct-Jev rates, and the mean weights benchmarks equally.

% Hidden comparison: The RL 8B + Luna row uses first-repeat seed 42 at $T=0.7$ and $N=5$ in local browsers. Its deltas use the displayed actor baseline, not a paired actor-alone evaluation.

The Jev 1.13.0~\cite{typesafe2026jev} selector uses five SFT-4B proposals per step and one evaluation run on all three benchmarks, with 30 steps and local browsers. Scores report overall success, counting invalid episodes as failures; means weight the three benchmarks equally. Gains use the displayed three-run SFT baseline.

Best-of-Q, PRO-CUA, WebDreamer, and WebArbiter run as drop-in replacements for the ADM in the same evaluation harness. At every step, the frozen OpenWebRL-SFT-4B actor samples five independent reasoning-and-action responses at temperature $1.0$ and top-$p$ $0.9$, with at most 1,024 response tokens, its full interaction history, and the current screenshot. Each baseline ranks the candidate responses, and its preferred candidate is executed; scalar-score ties go to the earlier sample. All other settings match the ADM rows. Each benchmark run uses one H200 that serves both the actor (SGLang) and the selector. These four baselines are each evaluated three times on all 595 WebVoyager, 300 OM2W, and 150 DeepShop tasks.

\paragraph{Best-of-Q-3B.}
Best-of-Q~\cite{bire2026best} ranks candidate actions with a Q-function on frozen VLM embeddings. Because this Q-function is fitted to transitions from its own actor, we retrain it with our actor on held-out training tasks, as for the other selectors. Following its architecture, we embed the state (task, executed-action history, current URL, and screenshot), the candidate's tool call, and the task text with a frozen Qwen2.5-VL-3B-Instruct, mean-pooling its final layer. Each 2,048-dimensional embedding is projected to 1,024 dimensions, and the concatenation passes through an MLP with widths $[1024, 1024, 512, 256, 128, 64]$, ReLU activations, and dropout $0.1$, ending in one output. Best-of-Q collects transitions online, first with $\epsilon$-greedy exploration and then with greedy rounds that execute $\arg\max_a Q$. We replay this procedure offline on the training split of the controlled rollout subset (approximately 1.3K states from 347 tasks), where every candidate was already executed and continued. ``Executing'' a candidate draws one of its recorded continuation outcomes without replacement. Round 0 follows the actor's first proposal with probability $1-\epsilon$ ($\epsilon=0.5$) and otherwise a uniformly random other candidate. Four greedy rounds follow, each retraining from scratch on all data collected so far, for 6,330 transitions in total. Because each executed candidate has an observed episode outcome, we regress $Q(s,a)$ onto this 0/1 Monte-Carlo return with a mean-squared error. Training uses Adam with a learning rate of $3\times10^{-4}$, cosine decay, weight decay $10^{-4}$, gradient clipping at $1.0$, a batch size of 128, and 200 epochs per round. We deploy the final-round Q-function.

\paragraph{PRO-CUA-4B.}
PRO-CUA~\cite{he2026pro} rewards its policy with a frozen Qwen3-VL-4B-Instruct~\cite{bai2025qwen3} process reward model. We use the same model and its released prompt and annotation code unchanged. The model sees the task, the executed-action history, the candidate's thought and action, and the pre-action screenshot, annotated with the target point, scroll or drag arrow, and typed text. Before annotation, we render our tool calls into PRO-CUA's action grammar. The model then outputs an \texttt{is\_correct} verdict. PRO-CUA's RL reward is the binary verdict. A selector needs a graded score, so we decode greedily with the released 512-token budget and score each candidate by the probability of \texttt{true} at the verdict token, renormalized over \texttt{true} and \texttt{false}. A response without a parseable verdict scores 0, as in the released reward.

\paragraph{WebDreamer-7B.}
WebDreamer~\cite{gu2024your} scores each candidate by imagining its outcome with a world model and judging the imagined state. As the world model we use the released Dreamer-7B (Qwen2-VL-7B) with WebDreamer's state-change prompt and the model card's temperature of $1.0$. WebDreamer expects each action described by its operation and target element, whereas our actor's tool calls specify only a screen point. We therefore describe each candidate by its tool call in words plus the actor's own reasoning, which names the intended target. The value model is a frozen Qwen3-VL-4B-Instruct~\cite{bai2025qwen3} prompted with WebDreamer's released evaluation prompt. It sees the task, action history, URL, current screenshot, and predicted state change. A reply scores 1 for success, 0.5 for failure judged on track, and 0 otherwise. We simulate one step per candidate, with no imagined follow-up actions, and draw one world-model sample and one value sample.

\paragraph{WebArbiter-7B.}
WebArbiter~\cite{zhang2026webarbiter} compares candidate actions pairwise from a text page representation. We follow the released pipeline and prompts: a knockout tournament in which WebArbiter-7B compares pairs of responses, decoded greedily with up to 2,048 tokens. Its input is the WebArena~\cite{zhou2024webarena} accessibility tree of the current viewport, the executed trajectory, the current URL, and a GPT-4o-mini~\cite{openai2024gpt4o} summary of the state difference from the previous step. The actor still acts from screenshots; the selector receives the accessibility tree extracted from the same page state. To make our coordinate-based actions legible to WebArbiter, we map each clicked point to the smallest enclosing interactive element in the tree and render the action in WebArbiter's bracket grammar. Typing targets the focused element. Points outside every element keep their pixel coordinates. Duplicate rendered actions enter the tournament once, so five samples yield at most four comparisons. The tournament winner is executed.

In Table~\ref{tab:selector-comparison}, we also compare the ADM with WebArbiter in WebArbiter's original setting, where a GPT-4o~\cite{openai2024gpt4o} actor proposes element-ID actions from the accessibility tree. We reproduce the released pipeline: the released policy prompt and parser, Web-Shepherd-style candidate generation (20 single-action samples per step at temperature $1.0$ and top-$p$ $0.9$, keeping the five most frequent), the full action space including the stop and infeasibility actions, and the released knockout tournament for WebArbiter-7B. WebArena-Lite~\cite{zhou2024webarena} uses the original site images, hosted fresh per task, on 129 Shopping, CMS, Reddit, and GitLab tasks (Map is not hosted), with the WebArena evaluators; its fuzzy-match judge runs on GPT-4.1~\cite{openai2025gpt41} because the original judge model is retired. At WebArbiter's 1024$\times$2490 viewport, this reproduction reaches a 48.3\% four-site mean, against the published 49.2\%. OM2W~\cite{xue2025illusion} runs the same pipeline on live sites at 1280$\times$720 and scores each episode with the OM2W judge. For the ADM rows, each candidate's target element is converted to a click point at the centre of its bounding box and rendered as an SFT-4B tool call; GPT-4o and WebArbiter read only the accessibility tree of the current viewport, while the ADM reads only the screenshot of the same state.

\subsection{Beyond-Web Environments}
\label{sec:appendix-beyond-web-protocols}

The OSWorld-Verified panel in Table~\ref{tab:benchmark-transfer-other} reports the selected 361-task comparisons: Qwen3.5-9B SFT succeeds on 201 tasks, its five-candidate ADM variant on 217, and GPT-6.1 Sol (xhigh) on 243. Qwen3.8-27B and GPT-6.1 Sol (medium) each use one candidate and succeed on 234 and 263 tasks, respectively. Percentages divide by 361, and selector gains use the unrounded SFT-actor rate.

The updated GiGPO WebShop comparison in Table~\ref{tab:benchmark-transfer-other} uses 500 tasks and reports greedy success of 40.2\%, GPT-6.1 Sol-of-5 success of 44.2\%, and the best ADM result of 41.8\% (the head reaches 41.6\%). In a separate GPT-6 Luna actor comparison, greedy versus GPT-6.1 Sol success is 81.3\% versus 93.3\% on ALFWorld and 29.2\% versus 29.8\% on WebShop; the ALFWorld gain is 11.9\% using unrounded rates.

\subsection{Computer Use Agent SFT Actor}
\label{sec:appendix-sft}

The CUA SFT actor is Qwen3.5-9B fine-tuned on successful trajectories from generated desktop tasks. Claude Opus 5 generates 544 tasks, each with a setup script and a program checker, with near-duplicate tasks removed. Qwen3.8-27B performs each task once, and 320 of the 544 trajectories pass the checker. After LLM judges remove flawed passes and recover failures caused by checker errors, 362 trajectories (6,474 step samples) remain for training. We fully fine-tune the language model and keep the vision encoder frozen. Training runs for 3 epochs with a learning rate of $3\times10^{-6}$(cosine decay, 10\% warmup) and a global batch size of 64.

\subsection{Success Metrics and Valid-Episode Results}
\label{sec:valid-only-success}

Valid-only success excludes invalid episodes, whereas overall success counts them as failures. Tables~\ref{tab:valid-label-teacher} and~\ref{tab:valid-head-architecture} give the valid-only counterparts to the label-teacher and architecture ablations. Appendix~\ref{sec:additional-comparisons} reports valid-only selector and policy-distillation results in Tables~\ref{tab:valid-selector-comparison} and~\ref{tab:valid-policy-distillation}.

For the selector comparison, episodes that hit a site block or harness failure are rerun once for every system, and those still invalid remain failures in the overall rates. Valid episodes make up 94--97\% of each system's runs. The lowest WebVoyager shares (94\% for Best-of-Q, PRO-CUA, and WebDreamer, against 99\% for the others) come from Wolfram Alpha blocking automated access during two of their three runs, which accounts for most of the gap between their overall and valid-only WebVoyager rates.
\begin{figure}[!htbp]\centering
\reportgroupheading{Valid-episode results support the supervision and architecture comparisons.}
\begin{minipage}[t]{.46\linewidth}\vspace{0pt}\appendixtableformat\begin{table}[!t]
\centering\footnotesize
\setlength{\tabcolsep}{2pt}
\begin{tabular*}{\linewidth}{@{\extracolsep{\fill}}llr@{}}
\toprule
Teacher & Evidence & Valid-only (\%) \\
\midrule
\multicolumn{2}{@{}l}{SFT-4B} & 41.1 \\
\midrule
GPT-6 Luna & Pre-exec. & 44.1\hspace{2pt}\tablegain{+3.0} \\
 & Lookahead & 46.7\hspace{2pt}\tablegain{+5.6} \\
GPT-5.5 & Pre-exec. & 43.9\hspace{2pt}\tablegain{+2.8} \\
 & Lookahead & \textbf{47.4}\hspace{2pt}\tablegain{+6.3} \\
\bottomrule
\end{tabular*}
\caption{\textbf{Valid-episode label-teacher ablation.} Lookahead labels improve ADM-23M on valid episodes. Gains are relative to SFT-4B.}
\label{tab:valid-label-teacher}
\end{table}
\end{minipage}\hfill
\begin{minipage}[t]{.52\linewidth}\vspace{0pt}\appendixtableformat\begin{table}[!t]
\centering\footnotesize
\setlength{\tabcolsep}{2pt}
\begin{tabular*}{\linewidth}{@{\extracolsep{\fill}}llr@{}}
\toprule
Model & Variant & Valid-only (\%) \\
\midrule
\multicolumn{2}{@{}l}{SFT-4B} & 40.9 \\
\midrule
ADM-23M & Joint Transformer & \textbf{47.4}\hspace{2pt}\tablegain{+6.5} \\
 & Joint MLP & 46.6\hspace{2pt}\tablegain{+5.7} \\
 & Independent Transformer & 47.3\hspace{2pt}\tablegain{+6.4} \\
 & Independent MLP & 46.8\hspace{2pt}\tablegain{+5.9} \\
ADM-4B & Decoder (GPT-5.5) & 47.0\hspace{2pt}\tablegain{+6.1} \\
\bottomrule
\end{tabular*}
\caption{\textbf{Valid-episode architecture comparison.} Compact head variants achieve similar valid-episode success. Gains are relative to SFT-4B.}
\label{tab:valid-head-architecture}
\end{table}
\end{minipage}
\end{figure}

\subsection{ADM Training and Supervision Details}
\label{sec:appendix-adm-training}

\paragraph{Action set construction.}
We construct training action sets from browser states along OpenWebRL-SFT-4B trajectories on training tasks. At each state, SFT-4B samples 80 next-action proposals at temperature $1.0$. In sampling order, these proposals form 16 consecutive five-action sets: proposals 1--5, 6--10, and so on. Each action set matches the five-candidate input used at deployment; duplicate actions within an action set are retained.

\paragraph{Filtering.}
We discard an action set if all five actions are identical, if it repeats an earlier action set from the same state, or if any candidate lacks executed $H=4$ lookahead evidence. Around nine of the 16 action sets survive per state. The lookahead teacher labels each retained action set with its preferred candidate.

\paragraph{Teacher-specific data statistics.}
The Luna-labeled dataset contains 20,525 action sets from 2,313 states and 896 tasks. The GPT-5.5-labeled dataset uses the same construction on the subset with labels available by November 2: 18,786 action sets from 2,112 states and 806 tasks. ADM-4B LoRA training uses these action sets directly, expanding tied best candidates into separate training examples; the GPT-5.5 dataset therefore yields 32,974 decoder-training examples.

\paragraph{Decoder and head architectures.}
Figure~\ref{fig:adm-architecture} contrasts a separate decoder, which re-encodes the decision context, with compact heads that reuse frozen actor representations. We compare independent and joint candidate scoring with transformer~\cite{vaswani2017attention} or MLP heads; the joint MLP compares each candidate with the mean representation of the others. The variants use the same preference-learning formulation, while their training data and optimization are specified below.

\reportfigure[.82\linewidth]{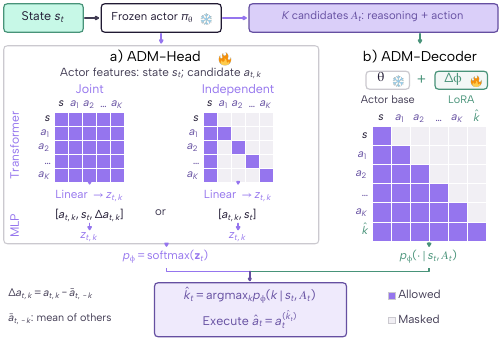}{\textbf{ADM architectures.} Compact heads reuse actor features; the decoder adapts frozen actor weights with LoRA. Both output preferences $p_\phi$; purple cells mark allowed attention.}{fig:adm-architecture}

\paragraph{Default ADM-4B initialization and training data.}
ADM-4B is initialized from the same OpenWebRL-SFT-4B checkpoint as the actor, using the Qwen3-VL architecture. The vision tower and multimodal projector remain frozen. Rank-32 LoRA adapters ($\alpha=64$, dropout $0.05$) update all language-model linear layers: query, key, value, and output projections, and gate, up, and down projections. The default training mixture contains 50,330 examples: 32,974 examples from our GPT-5.5 lookahead-labeled action sets and 17,356 unchanged text-only SFT pairs from \texttt{ZYao720/WebArbiter-Data}~\cite{zhang2026webarbiter}. The lookahead portion comprises 18,786 five-action sets from 2,112 SFT-4B states and 806 training tasks. Each candidate is executed and followed by three further actor steps ($H=4$); GPT-5.5 judges the resulting screenshot continuations. Tied best candidates each contribute a separate training example.

\paragraph{Decoder optimization and inference.}
The decoder receives the task, action history, current URL, screenshot, and five numbered candidate responses, including their thoughts, and generates the selected index in a JSON \texttt{selection} field. We fine-tune with LLaMA-Factory's \texttt{qwen3\_vl} template using supervised token-level cross-entropy on the selection output. Training uses two epochs, a learning rate of $10^{-4}$ with cosine decay and 5\% warmup, an effective batch size of 16 (four GPUs, two examples per device, and two gradient-accumulation steps), and bfloat16 precision. The maximum sequence length is 12,288 tokens, with images capped at 262,144 pixels. Training takes 6 hours 59 minutes on four H200 GPUs, approximately 28 GPU-hours. Inference uses greedy decoding through SGLang with JSON-schema-constrained output.

\paragraph{Head-training data statistics.}
The head-training dataset contains 20,508 five-action sets from 2,309 states and 896 tasks. A task-disjoint split yields 18,781 training and 1,727 validation action sets. These counts describe the head-training dataset separately from the teacher-specific decoder datasets above.

\paragraph{Equivalent-action targets.}
For equivalence-aware head training, we construct the target distribution from the teacher-selected action $a_t^+$:
\begin{equation}
\begin{aligned}
\mathbf y_t &= (y_{t,1},\ldots,y_{t,K}),\\
y_{t,k} &= \frac{\mathbf 1[a_t^{(k)}\sim a_t^+]}{\sum_{j=1}^{K}\mathbf 1[a_t^{(j)}\sim a_t^+]}.
\end{aligned}
\label{eq:equivalent-action-target}
\end{equation}
Here $\sim$ denotes equivalent executable actions, determined from tool calls rather than candidate reasoning and allowing small coordinate differences for point-based actions. Matching candidates share a total probability of $1$; all others receive zero. For example, with three candidates, a unique match gives $\mathbf y_t=(1,0,0)$, while two equivalent matching clicks give $\mathbf y_t=(0.5,0.5,0)$.

\paragraph{Controlled rollout subset.}
The subset dataset contains 1,738 states from 437 tasks, split into 1,390 training and 348 test states; 1,380 training states have all required labels and are used for training. The split is task-disjoint; each state has 2--5 distinct actions and eight complete continuations per action. The first three continuations supply outcome labels for Oracle action decisions, while the remaining five support held-out evaluation, excluding invalid outcomes.

All students in Table~\ref{tab:label-teacher-ablation} use frozen SFT-4B features; the default horizon $H=4$ supplies the immediate next state and three further continuation states per candidate.

\subsection{Hardware and Compute Resources}
\label{sec:appendix-compute}

\paragraph{Hardware.}
Experiments use NVIDIA H200 GPUs with 141 GB memory on the UW Tillicum cluster. Each evaluation job covers one benchmark run for one method and uses one H200, eight CPUs, and 120 GB RAM. ADM-4B LoRA training uses four H200s, 32 CPUs, and 480 GB RAM. Head training after feature extraction uses 16 CPUs without a GPU. Judging jobs use two CPUs and 16 GB RAM; some judging runs instead use a MIG slice comprising one-seventh of an H200. Judge API calls cost approximately \$0.005 per episode or less, separately from local compute.

\paragraph{Compute and latency.}
Table~\ref{tab:compute-resources} summarizes approximate training and evaluation costs. Figure~\ref{fig:performance-cost} sums actor and ADM inference FLOPs, including candidate generation: decoder FLOPs are estimated as $2P$ per uncached prompt or generated token, where $P$ is the parameter count, and head costs use logged operations. PFLOPs per task and model inference time are averaged equally across benchmarks; model timing excludes browser execution. Cost measurements and success means use different collection windows for some systems. Separately measured mean ADM decision latencies are 15\,ms for the head and 474\,ms for the decoder; actor candidate generation remains the dominant model-time cost.
\begin{appendixfulltable}% Source: user-supplied compute and hardware summaries, 2026-11-16.
\begin{table*}[!t]
\centering\small
\setlength{\tabcolsep}{4pt}
\begin{tabular*}{\textwidth}{@{\extracolsep{\fill}}lll@{}}
\toprule
Method family & Training compute & \shortstack[l]{Mean eval compute\\(three web benchmarks)} \\
\midrule
Actor alone ($N=1$) & --- & $\sim$4.1 GPU-h \\
ADM heads (23K--1.8B) & \shortstack[l]{1 GPU-h feature extraction,\\then minutes of CPU training} & $\sim$7 GPU-h \\
ADM-4B decoders & \shortstack[l]{$\sim$24 GPU-h\\(4 H200s, $\sim$6 h)} & $\sim$7.5 GPU-h \\
\bottomrule
\end{tabular*}
\caption{\textbf{Training/eval compute.} Frozen-feature heads require substantially less training compute than decoder fine-tuning. Compute estimates are approximate; evaluation values average the SFT-4B and RL-8B checkpoints, cover the three web benchmarks, and include actor inference.}
\label{tab:compute-resources}
\end{table*}
\end{appendixfulltable}

\section{Test-time Scaling Results}
\label{sec:additional-comparisons}

\subsection{Decision Accuracy and Matched Baseline Comparisons}
\label{sec:appendix-main-decision-comparisons}

\begin{appendixfulltable}\end{appendixfulltable}

\paragraph{ADM-4B leads three of four WebPRMBench metrics.} With actions-only inputs, it leads pairwise and Best-of-N accuracy at 74.8\% and 51.3\%, respectively (Table~\ref{tab:webprmbench}). This setting tests whether models can judge executable actions without relying on the actor's reasoning text. With released thoughts-plus-actions inputs, ADM-4B ranks first in pairwise accuracy at 89.9\% and second in Best-of-N at 74.4\%, behind WebArbiter-7B's 74.6\%. The two metrics test different decisions: correctly ordering many pairs does not guarantee choosing the best action from an entire set.

\appendixwraptable[.54\textwidth]{\begin{table}[t]
\centering\footnotesize
\setlength{\tabcolsep}{2pt}
\caption{\textbf{Matched comparison to WebArbiter.} ADM-4B outperforms WebArbiter on both benchmarks at $1280{\times}720$. All systems use GPT-4o actors; Mean averages the two benchmarks.}
\label{tab:selector-comparison}
\vspace{3pt}
\begin{tabular*}{\linewidth}{@{\extracolsep{\fill}}>{\raggedright\arraybackslash}p{.48\linewidth}rrr@{}}
\toprule
System & OM2W & \shortstack{WebArena-\\Lite} & Mean \\
\midrule
GPT-4o ($1024{\times}2490$) & 28.3 & 28.4 & 28.4 \\
GPT-4o ($1280{\times}720$) & 23.7 & 22.5 & 23.1 \\
+ WebArbiter-7B ($1024{\times}2490$) & \underline{29.2} & \textbf{48.3} & \underline{38.8} \\
+ WebArbiter-7B ($1280{\times}720$) & 24.2 & 38.8 & 31.5 \\
+ ADM-4B ($1280{\times}720$) & \textbf{35.5} & \underline{46.1} & \textbf{40.8} \\
\bottomrule
\end{tabular*}

\end{table}
}

\paragraph{ADM-4B outperforms WebArbiter with the same actor and viewport.} With GPT-4o and a $1280{\times}720$ viewport, ADM-4B improves success over WebArbiter-7B by 11.3\% on OM2W and 7.3\% on WebArena-Lite (Table~\ref{tab:selector-comparison}). The actor uses accessibility trees in both systems. ADM-4B jointly compares its five candidates using screenshots, whereas WebArbiter makes pairwise comparisons using accessibility trees. This comparison establishes an advantage for the complete ADM setup with a common actor; it does not separate the effects of visual inputs and joint comparison. Additional valid-episode comparisons follow below.

\subsection{Teacher Labels and Qualitative Lookahead}
\label{sec:appendix-teacher-labels}

\paragraph{Lookahead improves decisions without test-time rollouts.} With architecture and actor features fixed, GPT-5.5 and Luna lookahead labels improve ADM-23M success by 3.2\% and 2.9\%, respectively (Table~\ref{tab:label-teacher-ablation}). These gains come from the supervision, without adding test-time capacity. Figure~\ref{fig:lookahead-examples} illustrates the information lookahead supplies: $H=1$ resolves the Netflix task, while identifying the successful arXiv search requires $H=4$. However, stronger teacher decisions do not always yield stronger students: increasing the horizon does not improve student success monotonically (Fig.~\ref{fig:evidence-gains}). The relevant test is how well future-informed preferences can be learned from current context alone.

\begin{appendixfulltable}% Source: https://github.com/zixianma/OpenWebRL/blob/arm/openwebrl/docs/ARM_TEACHER_PRE_VS_LOOKAHEAD.md
% Same-window head-label comparison, November 3: three runs across three benchmarks.
% Label costs supplied by user, 2026-11-15: 18,781 training labels;
% 20,508 training + validation labels. USD/1k uses all labels.
% Teacher/evidence: training-label USD; all-label USD; USD/1k labels.
% Luna Pre-exec.: 12.49; 13.62; 0.66.
% Luna H=4: 57.40; 62.50; 3.05.
% GPT-5.5 Pre-exec.: 546.22; 595.18; 29.02.
% GPT-5.5 H=4: 2831.55; 3085.82; 150.47.
\begin{table}[t]
\centering\footnotesize
\setlength{\tabcolsep}{2pt}
\begin{tabular*}{\linewidth}{@{\extracolsep{\fill}}llrr@{}}
\toprule
ADM teacher & Evidence & USD / 1k labels & Overall (\%) \\
\midrule
\multicolumn{2}{@{}l}{SFT-4B} & --- & 39.6 \\
\midrule
GPT-6 Luna & Pre-exec. & \textbf{0.7} & 40.0\hspace{2pt}\tablegain{+0.5} \\
GPT-6 Luna & Lookahead & \underline{3.0} & \underline{42.9}\hspace{2pt}\tablegain{+3.3} \\
GPT-5.5 & Pre-exec. & 29.0 & 41.3\hspace{2pt}\tablegain{+1.7} \\
GPT-5.5 & Lookahead & 150.5 & \textbf{44.5}\hspace{2pt}\tablegain{+5.0} \\
\bottomrule
\end{tabular*}
\caption{\textbf{Label-teacher ablation.} Lookahead labels improve ADM-23M, while Luna offers cheaper supervision. Three-benchmark means use three runs; API cost covers 20,508 labels.}
\label{tab:label-teacher-ablation}
\end{table}
\end{appendixfulltable}

\subsection{Head Size and Architecture}
\label{sec:appendix-head-design}

\paragraph{Compact heads retain the benefits of lookahead.} Lookahead improves every tested head size, with task-paired intervals above zero (Fig.~\ref{fig:head-size-ablation}). The gain over pre-execution supervision is largest for ADM-4M: 5.7\%, versus 4.4\% for ADM-23M and 2.7\% for ADM-Head-1.8B. The smallest head also achieves the highest success in this comparison. Increasing capacity alone therefore does not replace informative supervision.

\appendixwraptable[.56\textwidth]{% Source: https://github.com/zixianma/OpenWebRL/blob/arm/openwebrl/docs/ARM_FINAL_RESULTS.md#final-selection-recipe3-head-arch-20261107
% Architecture round: November 6--7, two evaluations per head, one training seed.
% Earlier decoder rows: https://github.com/zixianma/OpenWebRL/blob/arm/openwebrl/docs/ARM_TEACHER_PRE_VS_LOOKAHEAD.md
% Architecture terms: https://github.com/zixianma/OpenWebRL/blob/arm/openwebrl/docs/arm_results/methods/selection-arch-overview-20261107.png
\begin{table}[t]
\centering\footnotesize
\setlength{\tabcolsep}{2pt}
\begin{tabular*}{\linewidth}{@{\extracolsep{\fill}}l@{\hspace{4pt}}lr@{}}
\toprule
Model & Variant & Overall (\%) \\
\midrule
\multicolumn{2}{@{}l}{SFT-4B} & 39.4 \\
\midrule
+ ADM-23M & Joint Transformer & \underline{43.6}\hspace{2pt}\tablegain{+4.2} \\
 & Joint MLP & \underline{43.6}\hspace{2pt}\tablegain{+4.2} \\
 & Independent Transformer & \underline{43.6}\hspace{2pt}\tablegain{+4.2} \\
 & Independent MLP & 43.3\hspace{2pt}\tablegain{+3.9} \\
+ ADM-4B & Decoder & \textbf{44.7}\hspace{2pt}\tablegain{+5.3} \\
\bottomrule
\end{tabular*}
\caption{\textbf{Architecture ablation.} ADM-23M variants approach ADM-4B success with fewer trainable parameters. Means use two runs per head and three for the decoder.}
\label{tab:head-architecture}
\end{table}
}

\paragraph{Head design has little effect among ADM-23M variants.} With labels, data, and loss fixed, joint and independent transformer or MLP heads all reach 43.3\%--43.6\% success, versus 39.4\% for the actor (Table~\ref{tab:head-architecture}). Useful preferences can therefore be learned from frozen actor features with several simple head designs. ADM-4B reaches 44.7\%, so the small spread among heads does not imply equivalence between heads and decoders.

\subsection{Beyond-Web Performance}
\label{sec:appendix-beyond-web}
Table~\ref{tab:benchmark-transfer-other} provides the detailed results underlying Fig.~\ref{fig:beyond-web}.

\paragraph{The ADM formulation extends beyond web browsing.} With Qwen3.5 actors, ADM-4B improves success by 4.4\% on OSWorld-Verified, 24.6\% on ALFWorld, and 8.2\% on WebShop (Fig.~\ref{fig:beyond-web}). It also improves GiGPO-trained actors by 5.2\% on ALFWorld and 1.6\% on WebShop. The gains extend to task-adapted actors and different interfaces. These experiments train each ADM on its own environment; they test the formulation across environments, rather than zero-shot transfer.

\begin{appendixfulltable}% Display API names standardized to GPT-6.1 Sol per user, 2026-11-16.
% OSWorld-Verified source efforts: standalone medium; selector xhigh.
% OSWorld, ALFWorld, and WebShop results split from the web-task table.
% ALFWorld/WebShop source: user-provided screenshot, 2026-11-06.
% ALFWorld 134 episodes: Greedy 53, Sol of 5 92, ADM 86, Head 84 successes.
% WebShop 500 episodes: Greedy 81, Sol of 5 134, ADM 122, Head 109 successes.
% Latest source: user screenshot dated 2026-11-09, supplied 2026-11-10.
% GiGPO WebShop (500 tasks): Greedy 40.2, GPT-6.1 Sol-of-5 44.2, ADM 41.8, Head 41.6.
% Luna actor: ALFWorld 81.3 -> Sol-of-5 93.3; WebShop 29.2 -> Sol-of-5 29.8.
% Source explicitly reports the Luna ALFWorld gain as +11.9 pp; retain it rather than recomputing from rounded rates.
\begin{table}[t]
\centering\footnotesize
\setlength{\tabcolsep}{2pt}
\newcommand{\wdmscore}[2]{\makebox[2.1em][l]{#1}\hspace{2pt}\makebox[3.2em][l]{\tablegain{#2}}}
\newcommand{\wdmbase}[1]{\makebox[2.1em][l]{#1}\hspace{2pt}\makebox[3.2em][l]{}}
\newcommand{\publicscore}[1]{#1\rlap{\textsuperscript{*}}}
% OSWorld-Verified source: user-selected rows from methods.csv (2026-11-11).
% CSV SHA256: 59ed704ed4a716128ebbe6df97df23905ef0b65a076c367076bc6e67093080ec
% Retain full method identities: this Qwen3.5-9B SFT actor is not OpenWebRL's SFT 4B.
\begin{minipage}[t]{.40\linewidth}\vspace{0pt}
\begin{tabular*}{\linewidth}{@{\extracolsep{\fill}}lr@{}}
\toprule
\rowcolor{gray!15}
\multicolumn{2}{@{}l}{\textbf{(a) OSWorld-Verified}} \\
System & \multicolumn{1}{c}{Success (\%)} \\
\midrule
Qwen3.8-27B~\cite{qwen2026qwen3827b} & \wdmbase{64.8} \\
\textcolor{gray}{GPT-6.1 Sol}~\cite{openai2026sol61} & \textcolor{gray}{\wdmbase{72.9}} \\
\midrule
Qwen3.5-9B SFT & \wdmbase{55.7} \\
+ ADM-4B & \wdmscore{60.1}{+4.4} \\
\textcolor{gray}{+ GPT-6.1 Sol} & \textcolor{gray}{\wdmscore{67.3}{+11.6}} \\
\bottomrule
\end{tabular*}
\end{minipage}
% Earlier computer-use panel, superseded by the CSV results above:
% \textbf{(a) Computer use}\par\vspace{3pt}
% \begin{tabular}{@{}lrr@{}}
% \toprule
% System & \multicolumn{1}{c}{OSWorld-Verified} & \multicolumn{1}{c}{OSWorld 2.0} \\
% \midrule
% Qwen3.5-9B SFT & \wdmbase{68.0} & \multicolumn{1}{c}{\todo{\textbf{TODO}}} \\
% \textcolor{gray}{\quad + GPT-6.1 Sol ADM} & \textcolor{gray}{\wdmscore{78.0}{+10.0}} & \multicolumn{1}{c}{\todo{\textbf{TODO}}} \\
% \quad + our ADM & \wdmscore{78.0}{+10.0} & \multicolumn{1}{c}{\todo{\textbf{TODO}}} \\
% % \midrule
% % GPT-6 Sol (xhigh)~\cite{openai2026solluna} & \multicolumn{1}{c}{\todo{\textbf{TODO}}} & \wdmbase{\publicscore{60.5}} \\
% % \quad + GPT-6 Sol ADM & \multicolumn{1}{c}{\todo{\textbf{TODO}}} & \multicolumn{1}{c}{\todo{\textbf{TODO}}} \\
% % \quad + our ADM & \multicolumn{1}{c}{\todo{\textbf{TODO}}} & \multicolumn{1}{c}{\todo{\textbf{TODO}}} \\
% \bottomrule
% \end{tabular}
\hfill
\begin{minipage}[t]{.57\linewidth}\vspace{0pt}
\begin{tabular*}{\linewidth}{@{\extracolsep{\fill}}lrr@{}}
\toprule
\rowcolor{gray!15}
\multicolumn{3}{@{}l}{\textbf{(b) ALFWorld and WebShop}} \\
System & \multicolumn{1}{c}{ALFWorld} & \multicolumn{1}{c}{WebShop} \\
\midrule
Qwen3.5-4B~\cite{qwen2026qwen354b} & \wdmbase{39.6} & \wdmbase{16.2} \\
+ ADM-4B & \wdmscore{64.2}{+24.6} & \wdmscore{24.4}{+8.2} \\
\textcolor{gray}{+ GPT-6.1 Sol} & \textcolor{gray}{\wdmscore{68.7}{+29.1}} & \textcolor{gray}{\wdmscore{26.8}{+10.6}} \\
% \quad + our ADM (head) & \wdmscore{62.7}{+23.1} & \wdmscore{21.8}{+5.6} \\
\midrule
GiGPO~\cite{feng2026group} &  \wdmbase{88.1} & \wdmbase{40.2} \\
+ ADM-4B & \wdmscore{93.3}{+5.2}& \wdmscore{41.8}{+1.6} \\
\textcolor{gray}{+ GPT-6.1 Sol} & \textcolor{gray}{\wdmscore{93.3}{+5.2}} & \textcolor{gray}{\wdmscore{44.2}{+4.0}} \\
% GiGPO + ADM head (not displayed): WebShop 41.6 (+1.4).
% \midrule
% GPT-6 Luna~\cite{openai2026solluna} & \wdmbase{81.3} & \wdmbase{29.2} \\
% \quad + GPT-6.1 Sol of 5 & \wdmscore{93.3}{+11.9} & \wdmscore{29.8}{+0.6} \\
% \quad + our ADM & \multicolumn{1}{c}{\todo{\textbf{TODO}}} & \multicolumn{1}{c}{\todo{\textbf{TODO}}} \\
% \midrule
% GPT-6 Sol & \multicolumn{1}{c}{\todo{\textbf{TODO}}} & \multicolumn{1}{c}{\todo{\textbf{TODO}}} \\
% \quad + GPT-6 Sol ADM & \multicolumn{1}{c}{\todo{\textbf{TODO}}} & \multicolumn{1}{c}{\todo{\textbf{TODO}}} \\
% \quad + our ADM & \multicolumn{1}{c}{\todo{\textbf{TODO}}} & \multicolumn{1}{c}{\todo{\textbf{TODO}}} \\
\bottomrule
\end{tabular*}
\end{minipage}
\caption{\textbf{Beyond-web performance.} ADM-4B improves success across desktop, household, and shopping tasks.}
\label{tab:benchmark-transfer-other}
\end{table}
\end{appendixfulltable}

\subsection{Lookahead with Matched Label Formats}
\label{sec:appendix-matched-label-formats}
\label{sec:matched-label-formats}

\textbf{Lookahead supervision improves compact ADM heads even when teacher label formats are matched.} We compare GPT-5.5 pre-execution and $H=4$ lookahead labels using the same prompt format, reasoning settings, output budget, and rationale-plus-index response format; the lookahead condition adds future evidence. Both label sets cover the same 8,802 five-action sets from 2,311 states and 896 tasks; heads use the 8,791 sets with cached actor features. We evaluate each condition over three runs during November 19--21, with SFT-4B evaluated in the same window (Table~\ref{tab:matched-label-formats}). Brackets report 95\% paired task-bootstrap intervals; gains use unrounded rates.

\textbf{Lookahead raises mean overall success over pre-execution by 7.3\% for ADM-4M and 3.4\% for ADM-23M.} The paired intervals are $[5.3,9.4]$ and $[1.4,5.5]$, respectively. ADM-4B reaches 46.7\% with either label set, with a paired difference of 0.0\% $[-1.9,2.0]$. These results show that future-informed supervision is particularly useful for compact heads in this setting, while the decoder can benefit from either label source. Each condition uses one training seed, so the ordering of the two head sizes does not establish a size effect.
\begin{appendixfulltable}% Source: https://github.com/zixianma/OpenWebRL/blob/arm/openwebrl/docs/ARM_FINAL_RESULTS.md#selection-g55-matched-labels-20261121
% November 19--21 experiment; overall means and paired gains only.
\begin{table}[!htbp]
\centering\footnotesize
\setlength{\tabcolsep}{2pt}
\begin{tabular*}{\linewidth}{@{\extracolsep{\fill}}llrr@{}}
\toprule
Model & Labels & Overall (\%) & Gain vs. SFT (\%) \\
\midrule
SFT-4B ($N=1$) & --- & 37.8 & --- \\
\midrule
ADM-4M & Pre-exec. & 37.2 & $-0.6\;[-2.7,\,1.5]$ \\
 & Lookahead & \textbf{44.5} & $+6.8\;[4.6,\,8.9]$ \\
\midrule
ADM-23M & Pre-exec. & 38.9 & $+1.1\;[-1.1,\,3.3]$ \\
 & Lookahead & \textbf{42.3} & $+4.6\;[2.5,\,6.6]$ \\
\midrule
ADM-4B & Pre-exec. & \textbf{46.7} & $+8.9\;[6.7,\,11.1]$ \\
 & Lookahead & \textbf{46.7} & $+8.9\;[6.8,\,11.2]$ \\
\bottomrule
\end{tabular*}
\caption{\textbf{Matched label formats.} Lookahead improves compact heads while the decoder reaches the same mean success with either label set. Overall success averages the three web benchmarks over three evaluation runs; gains use the SFT-4B evaluation from the same window.}
\label{tab:matched-label-formats}
\end{table}
\end{appendixfulltable}

\subsection{Head versus Decoder Decision Accuracy}
\label{sec:appendix-head-webprmbench}
\appendixbesidetable{\begin{table}[!t]
\centering\footnotesize
\setlength{\tabcolsep}{3pt}
\begin{tabular}{@{}lrrrr@{}}
\toprule
& \multicolumn{2}{c}{Actions only} & \multicolumn{2}{c}{Thoughts + actions} \\
\cmidrule(lr){2-3}\cmidrule(l){4-5}
Method & Pairwise & BoN & Pairwise & BoN \\
\midrule
ADM-4M & 66.8 & 40.6 & 76.4 & 59.0 \\
ADM-4B & \textbf{74.8} & \textbf{51.3} & \textbf{89.9} & \textbf{74.4} \\
\bottomrule
\end{tabular}
\caption{\textbf{Head and decoder decision accuracy.} ADM-4B outperforms ADM-4M on WebPRMBench in both input settings. Scores average four environments.}
\label{tab:head-webprmbench}
\end{table}
}{%
Table~\ref{tab:head-webprmbench} compares ADM-4M and ADM-4B on WebPRMBench. The head's lower offline decision accuracy complements the main-text end-to-end success and efficiency comparison in Fig.~\ref{fig:performance-cost}.}

\subsection{Extended Decision Model Comparisons}
\label{sec:appendix-selector-comparisons}

\textbf{ADM-4B also leads the decision model comparison when only valid episodes are considered.} Table~\ref{tab:valid-selector-comparison} gives the valid-only counterpart to the local-browser SFT-4B comparisons in Table~\ref{tab:benchmark-transfer}, including WebArbiter~\cite{zhang2026webarbiter}. WebArbiter-7B reaches 43.0\% overall success on WebVoyager, 29.7\% on OM2W, and 29.6\% on DeepShop, for a 34.1\% three-benchmark mean across three runs.

$^{\ast}$WebArbiter often fails on Amazon's anti-bot check page (19--32\% success on episodes that reach it versus 44--67\% otherwise), encountering more difficult anti-bot protection during its later evaluation.
\begin{appendixfulltable}\begin{table*}[!t]
\centering\footnotesize
\setlength{\tabcolsep}{2pt}
\begin{tabular*}{\textwidth}{@{\extracolsep{\fill}}lrrrr@{}}
\toprule
Method & WebVoyager & OM2W & DeepShop & Mean \\
\midrule
SFT-4B alone & 48.1 & 32.3 & 44.3 & 41.6 \\
\midrule
+ Best-of-Q-3B & \appendixscore{47.1}{-1.0} & \appendixscore{34.7}{+2.4} & \appendixscore{44.8}{+0.5} & \appendixscore{42.2}{+0.6} \\
+ PRO-CUA-4B & \appendixscore{45.2}{-2.9} & \appendixscore{35.1}{+2.8} & \appendixscore{44.9}{+0.6} & \appendixscore{41.7}{+0.1} \\
+ WebDreamer-7B & \appendixscore{49.8}{+1.7} & \appendixscore{36.5}{+4.2} & \appendixscore{48.1}{+3.8} & \appendixscore{44.8}{+3.2} \\
+ WebArbiter-7B & \appendixscore{46.2}{-1.9} & \appendixscore{34.7}{+2.4} & \appendixscore{33.0$^{\ast}$}{-11.3} & \appendixscore{38.0}{-3.6} \\
+ ADM-4B & \appendixscore{\textbf{52.2}}{+4.1} & \appendixscore{\textbf{42.4}}{+10.1} & \appendixscore{\textbf{49.3}}{+5.0} & \appendixscore{\textbf{48.0}}{+6.4} \\
\bottomrule
\end{tabular*}
\caption{\textbf{Valid-only decision model comparison.} This is the valid-only counterpart to the local-browser SFT-4B comparison in Table~\ref{tab:benchmark-transfer}, including WebArbiter; ADM-4B achieves the highest success on all three benchmarks. Each selector chooses among five SFT-4B proposals per step; rows are three-run means.}
\label{tab:valid-selector-comparison}
\end{table*}
\end{appendixfulltable}

\Needspace{11\baselineskip}
\subsection{OSWorld-V2}
\label{sec:appendix-osworld-v2}
\appendixwraptable[.50\textwidth]{% 30 rule-scored tasks from the 108 official OSWorld-V2 tasks; 100 steps; partial-credit scores.
% Qwen rows: V2-shared harness, T=1.0, thinking on, 20 screenshots folded every 10.
% GPT row: official V2 Responses-API harness (7b8d4ff), reasoning low; tasks 018/048 API errors -> 0.
% Base = Qwen3.5-9B; SFT = 9b-full-r5--train20260822--s306; ADM = armsel9b-r5k16cot-full8b ckpt-1563, N=5.
% Unrounded scores: base 0.68/30, SFT 1.64/30, ADM 2.29/30, GPT 13.93/30.
\begin{table}[t]
\centering\footnotesize
\begin{tabular}{@{}lrr@{}}
\toprule
Method & Score (\%) & Full-credit tasks \\
\midrule
Base 9B alone & 2.3 & 0 \\
SFT 9B alone & 5.5 & 0 \\
+ ADM & 7.6 & 0 \\
GPT-6.1 Sol (low) & 46.4 & 5 \\
\bottomrule
\end{tabular}
\caption{\textbf{OSWorld-V2 performance.} ADM improves partial-credit scores without completing additional tasks. Each row is one run on 30 OSWorld-V2 tasks with a 100-step limit.}
\label{tab:osworld-v2}
\end{table}}

We evaluate the Qwen3.5-9B base model, its SFT actor, the SFT actor with the ADM, and GPT-6.1 Sol (low) on 30 rule-scored tasks sampled from the 108 OSWorld-V2 tasks, with 100 steps per episode; GPT-6.1 Sol runs in the official OSWorld-V2 Responses-API harness. OSWorld-V2 awards partial credit in $[0,1]$, and scores average this credit over all 30 tasks.

Table~\ref{tab:osworld-v2} reports scores of 2.3\% for the base model, 5.5\% for the SFT actor, 7.6\% with ADM, and 46.4\% for GPT-6.1 Sol (low). OSWorld-V2 is substantially harder than OSWorld-Verified: none of the Qwen3.5-9B configurations completes any task with full credit.

\subsection{Lookahead Labels on OSWorld-Verified}
\label{sec:appendix-osworld-lookahead}
\appendixwraptable[.53\textwidth]{\begin{table}[t]
\centering\footnotesize
\begin{tabular}{@{}lrr@{}}
\toprule
Method & Score (\%) & Gain (\%) \\
\midrule
SFT 9B alone & 65.8 & --- \\
+ ADM, pre-execution labels & 57.8 & $-8.0$ \\
+ ADM, lookahead labels & 73.6 & $+7.8$ \\
\bottomrule
\end{tabular}
\caption{\textbf{Lookahead labels on OSWorld-Verified.} Lookahead labels improve ADM over pre-execution labels. Each row averages per-task partial credit over 50 OSWorld-Verified tasks from one run with a 50-step limit.}
\label{tab:osworld-lookahead}
\end{table}}

\textbf{The lookahead benefit extends to a separate 50-task desktop experiment.} Table~\ref{tab:osworld-lookahead} compares pre-execution and $H=1$ lookahead labels on 50 OSWorld-Verified tasks, using the Qwen3.5-9B SFT actor with five candidates and 50 steps per episode.

GPT-6.1 Sol (high) labels the same 1,039 states from 290 generated training tasks, with or without each candidate's post-action screenshot, and each label set fully fine-tunes a separate ADM from the actor. Scores average per-task partial credit across all 50 tasks: 65.8\% for the SFT actor, 57.8\% for pre-execution ADM, and 73.6\% for lookahead ADM.

\subsection{Action-Type Distributions}
\label{sec:appendix-action-types}

\begin{figure*}[!t]
\centering
\includegraphics[width=\textwidth]{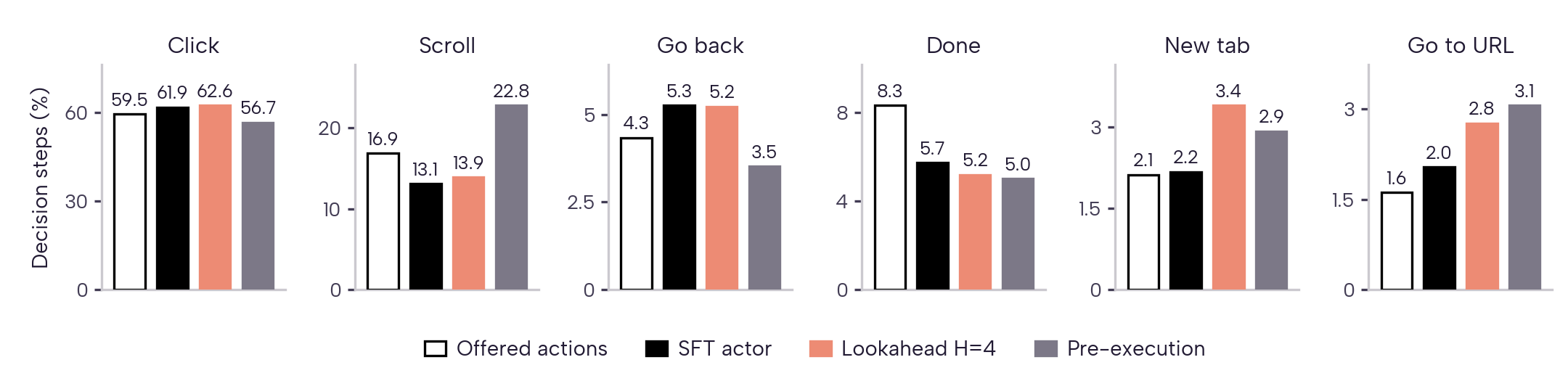}
\caption{\textbf{Action-type distributions.} Lookahead-trained heads select fewer scroll actions and more clicks than pre-execution heads. Hollow bars show offered candidates and other bars selected decisions; counts pool head sizes and runs, omitted categories remain in denominators, and y-axis ranges differ.}
\label{fig:appendix-action-types}
\end{figure*}

\textbf{Lookahead-trained heads select fewer scroll actions and more clicks than pre-execution heads.} Figure~\ref{fig:appendix-action-types} pools decisions across the 23K, 4M, 23M, and 1.8B heads, each evaluated over three runs during November 14--15. Scrolling accounts for 13.9\% of lookahead decisions versus 22.8\% with pre-execution supervision, while clicks increase from 56.7\% to 62.6\%. The lookahead distribution is closer to SFT-4B for these actions (13.1\% scrolling and 61.9\% clicks); it also preserves a similar share of back actions (5.2\% versus 5.3\% for SFT-4B), compared with 3.5\% for pre-execution heads. These shifts show that the supervision changes action preferences beyond task success alone. Frequencies weight head sizes, tasks, and benchmarks by their recorded event counts and describe decisions at different visited states; they do not establish that any action-type shift causes higher success.
% Source: https://github.com/zixianma/OpenWebRL/blob/arm/openwebrl/docs/arm_results/rl_integration/selection-head-action-types-avg-row-20261116.png

\section{Additional Offline Policy Improvement Results}
\label{sec:additional-offline-results}

\subsection{Filtered Trajectory Imitation}
\label{sec:appendix-filtered-sft}

Table~\ref{tab:filtered-sft-main-control} reports filtered SFT on complete successful ADM-guided trajectories, alongside its SFT-4B control.

\begin{appendixfulltable}\begin{table}[!htbp]
\centering\scriptsize
\setlength{\tabcolsep}{2pt}
\begin{tabular*}{\linewidth}{@{\extracolsep{\fill}}lrrrr@{}}
\toprule
Variant & WebVoyager & OM2W & DeepShop & Mean overall (\%) \\
\midrule
SFT-4B & 41.5 & 30.7 & 46.0 & 39.4 \\
Filtered SFT & 39.8\hspace{2pt}\tablegain{-1.7} & 30.7\hspace{2pt}\tablegain{+0.0} & 43.3\hspace{2pt}\tablegain{-2.7} & 37.9\hspace{2pt}\tablegain{-1.5} \\
\bottomrule
\end{tabular*}
\caption{\textbf{Filtered trajectory imitation.} Filtered SFT reaches 37.9\% mean success, compared with 39.4\% for SFT-4B. Gains use the actor control.}
\label{tab:filtered-sft-main-control}
\end{table}
\end{appendixfulltable}

\appendixwraptable[.40\textwidth]{\begin{table}[!t]
\centering\footnotesize
\setlength{\tabcolsep}{2pt}
\begin{tabular*}{\linewidth}{@{\extracolsep{\fill}}lr@{}}
\toprule
Variant & \shortstack{Mean valid-only\\(\%)} \\
\midrule
SFT-4B & 42.4 \\
\midrule
\shortstack[l]{Qwen teacher\\SFT (235B)} & 42.1\hspace{2pt}\tablegain{-0.3} \\
Filtered SFT & 41.7\hspace{2pt}\tablegain{-0.7} \\
DPO & 45.7\hspace{2pt}\tablegain{+3.3} \\
RPO & \textbf{49.9}\hspace{2pt}\tablegain{+7.5} \\
\bottomrule
\end{tabular*}
\caption{\textbf{Valid-episode policy distillation.} RPO achieves the highest mean valid-episode success. Gains are relative to SFT-4B; means weight the three web benchmarks equally.}
\label{tab:valid-policy-distillation}
\end{table}
}

Filtered SFT reaches 37.9\% mean success versus 39.4\% for SFT-4B; DPO and RPO reach 42.1\% and 45.1\% (Tables~\ref{tab:filtered-sft-main-control} and~\ref{tab:offline-transfer-main}). RPO improves on DPO by 3.0\%, retaining the chosen action as a direct likelihood target. Step-level preferences therefore transfer more effectively than successful-trajectory imitation in these recipes, although data and training differences prevent attributing the full gap to the objective alone.

\paragraph{Valid-Episode Policy Distillation Results.}
\label{sec:appendix-valid-policy-distillation}
\textbf{RPO retains the largest policy-distillation gain on valid episodes.} Table~\ref{tab:valid-policy-distillation} gives the valid-only counterpart to Table~\ref{tab:offline-transfer-main}, with a 7.5\% gain over SFT-4B.

\subsection{Training Settings and Data Sources}
\label{sec:appendix-offline-objectives}

For Table~\ref{tab:offline-transfer-ablations}, all runs are judged by GPT-5.6 Terra on OM2W. Overall success counts all 300 tasks, with invalid episodes counted as failures; valid-only success uses each run's valid subset. Additionally, unmarked rows average at least three evaluations of one checkpoint, the actor control is the mean of 23 runs, and $\Delta$ is the percentage-point gain over it. In joint-data variants, preference pairs combine ADM pairs, whose chosen action is the ADM's pick in successful episodes, and teacher pairs, whose chosen action is GPT-5.5's pick.

\begin{appendixfulltable}\begin{table}[!tbp]
\centering
\footnotesize
\setlength{\tabcolsep}{2pt}
\begin{tabular*}{\linewidth}{@{\extracolsep{\fill}}lrrrr@{}}
\toprule
 & \multicolumn{2}{c}{\shortstack{Overall\\(\%)}} & \multicolumn{2}{c}{\shortstack{Valid-only\\(\%)}} \\
\cmidrule(lr){2-3} \cmidrule(lr){4-5}
Actor training / data & Success & $\Delta$ & Success & $\Delta$ \\
\midrule
Actor (control) & 27.5 & --- & 31.3 & --- \\
\midrule
\multicolumn{5}{l}{\textit{RPO}} \\
\quad ADM pairs & 34.5 & $+7.0$ & 39.5 & $+8.2$ \\
\quad Head-ADM pairs & 33.1 & $+5.6$ & 38.0 & $+6.7$ \\
\quad Luna pairs (3 epochs)$^\ddagger$ & 35.3 & $+7.8$ & 40.8 & $+9.5$ \\
\quad Joint-data, Teacher + ADM $^\dagger$ & 32.0 & $+4.5$ & 37.8 & $+6.5$ \\
\midrule
\multicolumn{5}{l}{\textit{DPO}} \\
\quad ADM pairs ($\beta$=0.3)$^\dagger$ & \textbf{35.2} & $+7.7$ & \textbf{40.2} & $+8.9$ \\
\quad ADM pairs ($\beta$=0.5)$^\dagger$ & 34.1 & $+6.6$ & 38.7 & $+7.4$ \\
\quad Joint-data, Teacher + ADM ($\beta$=0.3)$^\dagger$ & 31.0 & $+3.5$ & 35.8 & $+4.5$ \\
\midrule
\multicolumn{5}{l}{\textit{SFT}} \\
\quad Actor rollouts & 29.2 & $+1.7$ & 33.1 & $+1.8$ \\
\quad Qwen 235B rollouts & 30.9 & $+3.4$ & 35.0 & $+3.7$ \\
\bottomrule
\end{tabular*}
\caption{\textbf{Offline training ablations.} Preference training generally outperforms SFT on OM2W. Data sources appear below training variants; $^\dagger$ denotes three seeds; $^\ddagger$ denotes a single evaluation, excluded from the bold ranking.}
\label{tab:offline-transfer-ablations}
\end{table}\end{appendixfulltable}

\paragraph{Objective settings.}
We use the DPO and RPO objectives in Eqs.~\ref{eq:dpo}--\ref{eq:rpo}. Our default RPO uses $\beta=0.1$ and $\lambda=1$; Table~\ref{tab:offline-transfer-ablations} specifies the DPO ablation values. RPO combines the contrastive signal that filtered SFT lacks with a likelihood term that counters DPO's tendency to lower the probability of chosen responses: in preliminary experiments, DPO reduced the held-out log-probability of chosen responses on every pair, while RPO kept it nearly unchanged~\cite{liu2024provably}.

\subsection{Lookahead-Guided Policy Improvement}
\label{sec:appendix-offline-supervision}
Table~\ref{tab:offline-transfer-decoder} compares offline policy updates using supervision from lookahead-trained ADM-4B. Both DPO and RPO improve on the displayed SFT-4B control, with RPO achieving the highest mean success.
\begin{appendixfulltable}
\begin{table*}[!tbp]
\centering\small
\setlength{\tabcolsep}{4pt}
\begin{tabular*}{\textwidth}{@{\extracolsep{\fill}}lrrrrr@{}}
\toprule
 & \multicolumn{4}{c}{Overall (\%)} & Valid-only (\%) \\
\cmidrule(lr){2-5} \cmidrule(lr){6-6}
Variant & WebVoyager & OM2W & DeepShop & Avg & Avg \\
\midrule
\shortstack[l]{SFT-4B} & 41.5 & 30.7 & 46.0 & 39.4 & 42.4 \\
Qwen teacher SFT (235B) & 43.7\hspace{2pt}\tablegain{+2.2} & 33.3\hspace{2pt}\tablegain{+2.6} & 41.3\hspace{2pt}\tablegain{-4.7} & 39.4\hspace{2pt}\tablegain{+0.0} & 42.1\hspace{2pt}\tablegain{-0.3} \\
\midrule
\multicolumn{6}{@{}l}{\emph{GPT-5.5-Lookahead ADM-4B: Policy Distillation}} \\
DPO$^\dagger$ & 45.0\hspace{2pt}\tablegain{+3.5} & 35.8\hspace{2pt}\tablegain{+5.1} & 49.0\hspace{2pt}\tablegain{+3.0} & 43.3\hspace{2pt}\tablegain{+3.9} & 46.7\hspace{2pt}\tablegain{+4.3} \\
\textbf{RPO}$^\dagger$ & \textbf{45.9}\hspace{2pt}\tablegain{+4.4} & \textbf{36.0}\hspace{2pt}\tablegain{+5.3} & \textbf{50.3}\hspace{2pt}\tablegain{+4.3} & \textbf{44.1}\hspace{2pt}\tablegain{+4.7} & \textbf{47.5}\hspace{2pt}\tablegain{+5.1} \\
\bottomrule
\end{tabular*}
\caption{\textbf{Lookahead-guided policy improvement.} RPO gives the largest policy-improvement gain with lookahead-trained ADM-4B. Training uses GPT-5.5 lookahead labels; $^\dagger$ marks two-run means.}
\label{tab:offline-transfer-decoder}
\end{table*}
\end{appendixfulltable}

\subsection{Actor-State versus ADM-State Training}
\label{sec:appendix-offline-states}
Table~\ref{tab:offline-state-ablation} compares training on actor-visited and ADM-guided states for DPO and RPO. Varying the state distribution changes individual benchmarks by up to 4.9 points in either direction, but averages stay within 1.4 points under both DPO and RPO. ADM supervision is therefore effective regardless of which policy generates the training states.
\begin{appendixfulltable}\begin{table*}[!tbp]
\centering\small
\setlength{\tabcolsep}{4pt}
\begin{tabular*}{\textwidth}{@{\extracolsep{\fill}}lrrrrr@{}}
\toprule
 & \multicolumn{4}{c}{Overall (\%)} & Valid-only (\%) \\
\cmidrule(lr){2-5} \cmidrule(lr){6-6}
Variant & WebVoyager & OM2W & DeepShop & Avg & Avg \\
\midrule
\multicolumn{6}{@{}l}{\emph{DPO}} \\
ADM-executed states & 45.6 & 36.0 & 44.7 & 42.1 & 45.4 \\
Actor-visited states & 46.3\hspace{2pt}\tablegain{+0.7} & 35.7\hspace{2pt}\tablegain{-0.3} & 40.0\hspace{2pt}\tablegain{-4.7} & 40.7\hspace{2pt}\tablegain{-1.4} & 44.2\hspace{2pt}\tablegain{-1.2} \\
\midrule
\multicolumn{6}{@{}l}{\emph{RPO}} \\
ADM-executed states & 47.1 & 33.3 & 45.0 & 41.8 & 46.0 \\
Actor-visited states & 45.4\hspace{2pt}\tablegain{-1.7} & 38.2\hspace{2pt}\tablegain{+4.9} & 42.0\hspace{2pt}\tablegain{-3.0} & 41.9\hspace{2pt}\tablegain{+0.1} & 45.7\hspace{2pt}\tablegain{-0.3} \\
\bottomrule
\end{tabular*}
\caption{\textbf{State-distribution ablation.} We compare ADM supervision on ADM-executed versus actor-visited states. Labels use the ADM of Table~\ref{tab:offline-transfer-main}, and all entries are two-run means.}
\label{tab:offline-state-ablation}
\end{table*}
\end{appendixfulltable}

\section{Additional Online Policy Improvement Results}
\label{sec:additional-online-results}

\subsection{Reward Formulation and Label Eligibility}
\label{sec:adm-rl-reward-details}

As in Eq.~\ref{eq:wdm-rl}, $a_t$ denotes the executed candidate entry, $\hat a_t$ the ADM-selected entry, and $A_t$ the outcome advantage. At each executed turn, we sample four additional candidate responses at the same state and ask the ADM to select among the resulting $K=5$ entries, presented in randomized order. We track candidate identities through this permutation: index $0$ denotes the executed response and indices $1$--$4$ denote the additional responses. If $\hat j_t$ is the selected candidate's original index, the unscaled bonus is
\begin{equation}
    b_t=\mathbf{1}[a_t=\hat a_t]-\frac{1}{K}=\mathbf{1}[\hat j_t=0]-\frac{1}{K},
    \qquad A'_t=A_t+\beta m_t b_t,
\end{equation}
where $m_t$ is an eligibility mask. The default gate admits labeled turns with at least two distinct canonical executable actions among the five candidates; the strict alternative requires all five to be distinct. Unlabeled or ineligible turns retain $A_t$. Agreement is by candidate index, not executable-action equivalence: selecting a duplicate of the executed action at another index gives $b_t=-1/5$. We use $\beta=0.5$ so the action bonus remains relatively small while outcome reward dominates. For all-failure groups, outcome-only group-relative advantages vanish, whereas the ADM bonus still distinguishes agreement from disagreement on eligible turns.

An implemented action-class variant instead uses
\begin{equation}
    b_t^{\mathrm{eq}}=\mathbf{1}[c(\hat a_t)=c(a_t)]-\frac{M_t}{K},
\end{equation}
where $c$ maps a response to its canonical executable action and $M_t$ counts candidates equivalent to the executed action. This variant is not used in the reported runs. Tables~\ref{tab:rl-ablations} and~\ref{tab:rl-difficulty} report alternative labeling, group-sampling, and credit-assignment settings.

Figure~\ref{fig:rl-ablation-setups} visualizes the group-sampling, label-gating, and credit-assignment choices shared by the following ablations.
\rlablationevidence

For reweighting, the outcome advantage $A_t$ is shared by turns in a trajectory. Let $u_t=m_t b_t$ and set
\begin{equation}
\begin{aligned}
 v_t &= \exp\!\left(\lambda\,\operatorname{sign}(A_t)u_t\right),\\
 w_t &= \frac{v_t}{\frac{1}{L}\sum_{j=1}^{L}v_j},\qquad A'_t=A_t w_t.
\end{aligned}
\end{equation}
where $L$ is the number of trainable turns in the trajectory and $\lambda=0.5$. Preferred turns receive larger positive credit when $A_t>0$ and a smaller penalty when $A_t<0$; normalization preserves the trajectory mean, and $A_t=0$ remains zero.

\subsection{Reward and Sampling Ablations}
\label{sec:appendix-rl-ablations}
\label{sec:rl-reward-ablations}

\begin{appendixfulltable}\begin{table*}[!tbp]
\centering
\footnotesize
\setlength{\tabcolsep}{3pt}
\begin{tabular*}{\textwidth}{@{\extracolsep{\fill}}lcccrr@{}}
\toprule
Variant & Training groups & Label gate & RL credit & \shortstack{Iter. 90\\Valid-only (\%)} & $\Delta$ control \\
\midrule
Outcome-only (48 groups) & $48M$ & --- & $A_t$ & 45.5 & --- \\
Outcome-only (56 groups) & $56M$ & --- & $A_t$ & 45.1 & $-0.3$ \\
\textbf{ADM bonus (ours)} & $48M$ + up to $8F$ & Relaxed & $A_t+\beta m_t b_t$ & \textbf{55.1} & $\mathbf{+9.6}$ \\
\midrule
\multicolumn{6}{l}{\emph{Action-label rules}} \\
Strict gate & $48M$ + up to $8F$ & Strict & $A_t+\beta m_t b_t$ & \underline{54.6} & $\mathbf{+9.1}$ \\
Strict gate, no extra failure groups & $48M$ & Strict & $A_t+\beta m_t b_t$ & 53.1 & $\mathbf{+7.6}$ \\
\midrule
\multicolumn{6}{l}{\emph{Failure-group sampling}} \\
No extra failure groups & $48M$ & Relaxed & $A_t+\beta m_t b_t$ & 52.4 & $\mathbf{+6.9}$ \\
Replace groups with failures & $(48-n)M+nF$ & Strict & $A_t+\beta m_t b_t$ & 46.5 & $\mathbf{+1.0}$ \\
\midrule
\multicolumn{6}{l}{\emph{Credit assignment (no added failures)}} \\
ADM reweighting & $48M$ & Relaxed & $A_t\times w_t$ & 49.8 & $\mathbf{+4.3}$ \\
\bottomrule
\end{tabular*}
\caption{\textbf{RL reward ablations.} The main ADM bonus achieves the highest iteration-90 valid-episode OM2W success among these recipes. Each checkpoint is evaluated once with local browsers; Fig.~\ref{fig:rl-ablation-setups} defines the training setups.}
\label{tab:rl-ablations}
\end{table*}
\end{appendixfulltable}

Table~\ref{tab:rl-ablations} uses historical local-browser evaluations with the GPT-4.1~\cite{openai2025gpt41} action-history judge, actor $T=0$, and 30 turns. Its rows vary action labels, failure-group sampling, or credit assignment.

\begin{appendixfulltable}% Source: ARM_SUMMARY.md, failure-beta1 and failure-sampling40% runs.
% Full-300 iteration-20 counts from arm_rl_interactive.html:
% strict gate: 85/300, 236 valid; beta_F=1: 99/300, 237 valid;
% q_F=40%: 83/300, 222 valid; main relaxed gate: 101/300, 228 valid.
\begin{table*}[!tbp]
\centering\footnotesize
\setlength{\tabcolsep}{4pt}
\begin{tabular*}{\textwidth}{@{\extracolsep{\fill}}lcccrr@{}}
\toprule
Recipe & Label gate & $\beta_F$ & Label sampling $q_F$ & Overall (\%) & Valid-only (\%) \\
\midrule
\textbf{ADM bonus (ours)} & Relaxed & 0.5 & 20\% & \textbf{33.7} & \textbf{44.3} \\
\midrule
Strict-gate reference & Strict & 0.5 & 20\% & 28.3 & 36.0 \\
Stronger failure bonus & Strict & 1.0 & 20\% & \underline{33.0} & \underline{41.8} \\
More failure-turn labels & Strict & 0.5 & 40\% & 27.7 & 37.4 \\
\bottomrule
\end{tabular*}
\caption{\textbf{Iteration-20 bonus-strength and sampling ablations.} The main relaxed-gate recipe has the highest success; a stronger failure bonus improves the strict-gate reference. All recipes add up to eight failure groups during training and are evaluated once on OM2W at iteration 20.}
\label{tab:rl-beta-sampling}
\end{table*}
\end{appendixfulltable}

\begingroup\interlinepenalty=10000
\paragraph{Failure-bonus strength and label sampling.}
\textbf{The available $\beta$ and sampling-rate ablations measure early training rather than iteration-90 performance.} Table~\ref{tab:rl-beta-sampling} compares the strict-gate reference with either a doubled failure-group bonus ($\beta_F=1$ versus $0.5$) or doubled failure-turn label-attempt probability ($q_F=40\%$ versus $20\%$). Mixed groups retain $\beta_M=0.5$ and $q_M=20\%$. At iteration 20, the stronger bonus reaches 33.0\% overall success versus 28.3\% for the strict-gate reference; the higher sampling rate reaches 27.7\%. The main relaxed-gate recipe reaches 33.7\% overall and 44.3\% valid-only success, slightly above the stronger strict-gate bonus (41.8\% valid-only). These historical single evaluations use different collection windows and do not establish the best long-run setting; both ablations have recorded evaluations only through iteration 20.
\par\endgroup

\paragraph{Validation curves.}
\label{sec:appendix-rl-validation-success}

\begin{figure*}[!t]
\centering
\includegraphics[width=\textwidth]{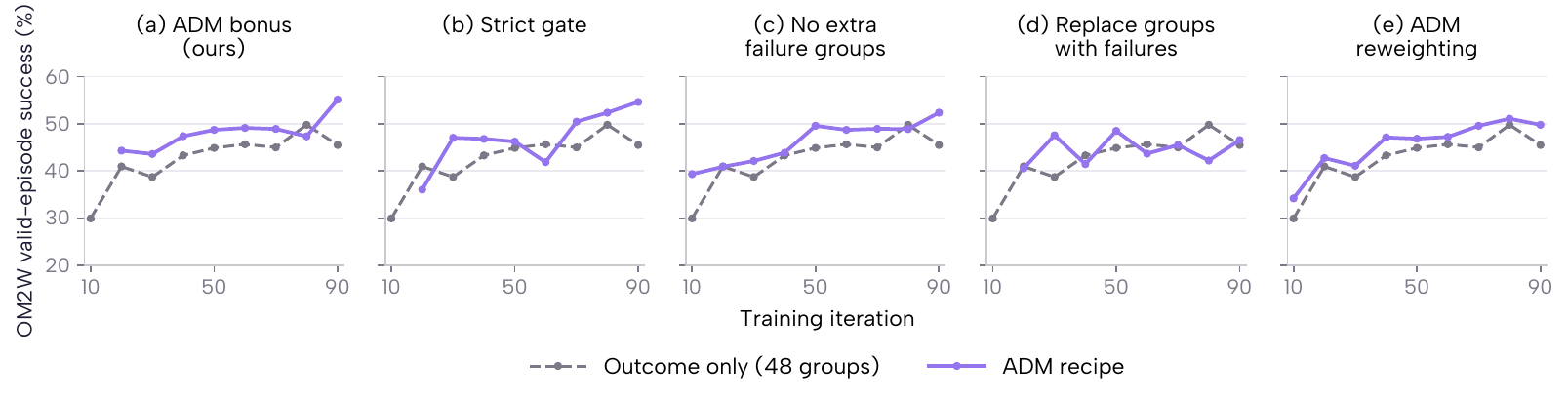}
\caption{\textbf{RL checkpoint validation curves.} Each panel compares one ADM recipe with the same 48-group outcome-only control; panel (a) shows the main recipe. Markers show single, unsmoothed checkpoint evaluations through iteration 90 using valid-episode OM2W success in local browsers (GPT-4.1 judge, actor $T=0$); axes are shared.}
\label{fig:rl-validation-success}
\end{figure*}

\textbf{Additive ADM bonus variants outperform failure-group replacement and ADM reweighting at iteration 90.} Figure~\ref{fig:rl-validation-success} compares five ADM recipes with the same 48-group outcome-only control. Each checkpoint is evaluated once on the 300-task OM2W benchmark using valid-episode success. The main and strict-gate recipes finish above replacement and reweighting, while the no-extra-failure-group variant remains competitive. Collection windows and optimizer-update counts differ, so these learning-curve comparisons are descriptive; repeated checkpoint evaluations are reported separately.

% Data: https://github.com/zixianma/OpenWebRL/blob/arm/openwebrl/docs/rl_results/arm_rl_interactive.html
% Reproduce: python fig/plot_rl_validation_success.py

\FloatBarrier
\subsection{Stealth-Browser Evaluation}
\label{sec:appendix-rl-stealth}

Table~\ref{tab:rl-difficulty} reports repeated stealth-browser evaluations of the setup choices illustrated in Fig.~\ref{fig:rl-ablation-setups}.
\begin{appendixfulltable}% Source: https://github.com/zixianma/OpenWebRL/blob/arm/openwebrl/docs/ARM_SUMMARY.md#arm-stealth90-five-method-summary-20261007
% Overall: arm_results/rl_integration/stealth-iteration90-five-method-overall-ci.json
% Medium--Hard: sum medium/hard successes and valid counts within each repeat,
% then average the three per-repeat valid-only ratios from
% arm_results/rl_integration/stealth-o4-t06-iteration90-five-method-difficulty.json.
% Simplified setup key adapted from:
% https://github.com/zixianma/OpenWebRL/blob/arm/openwebrl/docs/arm_results/methods/arm_rl_method_choices.svg
% Editable vector source: fig/draw_rl_setup_key.swift (Albert Sans; shared purple/salmon palette).
\begin{table*}[!tbp]
\centering
\footnotesize
\setlength{\tabcolsep}{3pt}
\begin{tabular*}{\textwidth}{@{\extracolsep{\fill}}lcccrr@{}}
\toprule
Variant & Training groups & Label gate & RL credit & Overall (\%) & \shortstack{Medium--Hard\\Valid-only (\%)} \\
\midrule
Outcome-only & $48M$ & --- & $A_t$ & 55.2 & 52.3 \\
\midrule
\textbf{ADM bonus (ours)} & $48M$ + up to $8F$ & Relaxed & $A_t+\beta m_t b_t$ & \underline{58.8}\hspace{2pt}\tablegain{+3.6} & \textbf{58.3}\hspace{2pt}\tablegain{+6.0} \\
Strict gate & $48M$ + up to $8F$ & Strict & $A_t+\beta m_t b_t$ & 58.4\hspace{2pt}\tablegain{+3.2} & \underline{56.0}\hspace{2pt}\tablegain{+3.7} \\
No extra failure groups & $48M$ & Relaxed & $A_t+\beta m_t b_t$ & \textbf{59.0}\hspace{2pt}\tablegain{+3.8} & 53.5\hspace{2pt}\tablegain{+1.3} \\
ADM reweighting & $48M$ & Relaxed & $A_t\times w_t$ & 56.2\hspace{2pt}\tablegain{+1.0} & 51.5\hspace{2pt}\tablegain{-0.8} \\
\bottomrule
\end{tabular*}
\caption{\textbf{RL checkpoint evaluations in stealth browsers.} The main ADM recipe gains 3.6\% overall and 6.0\% on Medium--Hard tasks over the outcome-only control. Each iteration-90 checkpoint is evaluated three times on OM2W; Medium--Hard scores use valid episodes.}
\label{tab:rl-difficulty}
\end{table*}
\end{appendixfulltable}

Figure~\ref{fig:rl-ablation-setups} separates three setup choices. A mixed-outcome group ($M$) contains five trajectories for one task, while a failure group ($F$) contains five valid failures; the main recipe uses 48 mixed groups plus up to eight additional failure groups. These trajectory groups are distinct from the candidate responses at a labeled state. The relaxed gate requires at least two distinct executable actions among valid candidate responses, while the strict gate requires all responses to be distinct. ADM credit rewards selection of the exact executed response: the bonus adds $\beta m_t b_t$ to the outcome advantage $A_t$, whereas reweighting multiplies $A_t$ by normalized ADM weights $w_t$ that preserve its trajectory mean and sign.
The stealth-browser evaluations in Table~\ref{tab:rl-difficulty} use the o4-mini~\cite{openai2025o4mini}/AgentTrek~\cite{xu2025agenttrek} judge, actor $T=0.6$, and 30 turns, with three evaluations per checkpoint. Overall success uses all 300 tasks. The Medium--Hard cohort contains 220 tasks before invalid episodes are excluded; valid-only success uses the remaining valid episodes in each repeat.

\subsection{Repetition Analysis}
\label{sec:repetition-protocol}

\paragraph{Action rewards improve success and reduce repetition.} ADM-guided RL improves three-run OM2W success by 6--8\% over outcome-only training and maintains a higher validation trend (Fig.~\ref{fig:rl-curves}b). At the three-call threshold, repetition is 20.3\%, versus 39.0\% and 27.7\% for the 48- and 56-group controls; success gains are 8.0\% and 6.1\% (panel c). The repetition ordering persists across thresholds of two to five identical actions (panel d). Less revisiting complements the success gains, motivating further study of exploration without establishing a causal link between repetition and success.

Figure~\ref{fig:rl-curves}(c,d) uses the iteration-90 local-browser three-run cohort, separate from the historical learning-curve evaluations. The metric counts a valid episode when an identical saved first tool call occurs at least $R$ times, excluding wait and done calls; occurrences need not be consecutive. Here $R$ is the repetition threshold (labeled $K$ in the figure), distinct from the candidate count. Matching uses the saved call and arguments without URL or string normalization. Both successful and failed episodes enter the denominator. Rates pool counts across three runs rather than averaging their percentages.

Error bars are marginal, pointwise percentile intervals from 20,000 resamples of 300 task clusters, preserving all repeats and methods. They are conditional on the fixed checkpoints and evaluation windows, and exclude training-seed and evaluation-window uncertainty. They are neither joint confidence regions in panel (c) nor simultaneous intervals across thresholds in panel (d).

\FloatBarrier
\end{document}